\documentclass{article}

\usepackage{amsmath,amssymb,amsthm,mathtools}
\usepackage{booktabs,multirow,enumitem,microtype}
\usepackage{graphicx}
\usepackage[dvipsnames]{xcolor}
\usepackage{arxiv}
\usepackage[colorlinks=true,linkcolor=NavyBlue,citecolor=NavyBlue,urlcolor=NavyBlue]{hyperref}
\usepackage{cleveref}

\graphicspath{{figures/}}

\newtheorem{theorem}{Theorem}
\newtheorem{lemma}{Lemma}
\newtheorem{proposition}{Proposition}
\newtheorem{corollary}{Corollary}
\theoremstyle{definition}
\newtheorem{definition}{Definition}
\newtheorem{assumption}{Assumption}
\theoremstyle{remark}
\newtheorem{remark}{Remark}

\crefname{assumption}{Assumption}{Assumptions}
\crefname{lemma}{Lemma}{Lemmas}
\crefname{proposition}{Proposition}{Propositions}
\crefname{corollary}{Corollary}{Corollaries}
\crefname{definition}{Definition}{Definitions}
\crefname{theorem}{Theorem}{Theorems}
\crefname{remark}{Remark}{Remarks}
\crefname{algorithm}{Algorithm}{Algorithms}
\crefname{figure}{Figure}{Figures}
\crefname{table}{Table}{Tables}
\crefname{section}{Section}{Sections}
\crefname{appendix}{Appendix}{Appendices}

\newcommand{\E}{\mathbb{E}}
\newcommand{\R}{\mathbb{R}}
\newcommand{\norm}[1]{\left\|#1\right\|}
\newcommand{\Dt}{\widetilde D}
\newcommand{\cB}{\mathcal{B}}
\newcommand{\cL}{\mathcal{L}}
\newcommand{\cF}{\mathcal{F}}
\newcommand{\bias}{\mathfrak{b}}
\newcommand{\uroff}{u_{\mathrm{fp}}}

\arxivtitlerunning{Surrogate Tracking for Single-Loop Hessian-Free Bilevel Optimization}

\begin{document}

\arxivtitle{Surrogate Tracking for Single-Loop Hessian-Free Bilevel Optimization:\\
Sharp $\kappa^4$ Scaling and Tight Step Sizes}

\arxivauthors{Jialin Ying, Guohua Wu, and Yihuan Liao$^{*}$}
\arxivaffiliations{Department of Automation, Central South University, Changsha, China\\
$^{*}$Corresponding author: Yihuan Liao (\texttt{225189@csu.edu.cn})}

\makearxivtitle

\begin{abstract}
Single-loop bilevel algorithms achieve optimal sample complexity, yet rely on exact Hessian- and
Jacobian-vector products whose retained autodiff graphs inflate memory and runtime on large models.
Replacing second-order products with directional finite differences yields a fully Hessian-free
single-loop template, but existing theory faces two barriers: restrictive difference steps such as
$\delta \lesssim \epsilon$ or $\epsilon^{1.5}$ that fall below floating-point roundoff, and severe
condition-number scaling of $\kappa^{12}$--$\kappa^{24}$. We overcome both barriers through
\emph{exact surrogate tracking} and \emph{function-value Lyapunov decomposition}. Restricted to a
clipping ball $\cB_R$, a difference quotient acts not as a noisy perturbation of the exact product
but as an unbiased evaluation of a smooth surrogate map with $\delta$-independent Lipschitz moduli,
eliminating $\delta$ from variance-reduced recursions and isolating truncation bias to a clean
stationarity floor. We then construct a four-part Lyapunov function combining the upper objective,
a lower function-value potential $\Phi_y$, a local-curvature quadratic potential $\Phi_z$, and a
split-staleness estimator residual. Canceling intermediate errors via telescoping sums relaxes
finite-sum scaling from $\kappa^{12}$ to $\kappa^4$, STORM scaling from $\kappa^{18}$ to $\kappa^9$,
and difference steps to tight $\Theta(\sqrt\epsilon)$ for forward differences and
$\Theta(\epsilon^{1/4})$ for central differences. Plugging standard estimators into this framework
yields the FD-SPABA, FD-SFFBA, FD-SAGA, FD-SRMBA, and FD-SOBA suite, delivering $1.59\times$
speedup with $2.83\times$ lower memory at $d_y=102\,400$ and $2.3\times$ speedup with $3.1\times$
lower memory on ResNet-18 CIFAR-10 hyper-cleaning.
\end{abstract}

\section{Introduction}\label{sec:intro}

Nonconvex-strongly-convex bilevel optimization underpins hyperparameter tuning, meta-learning, and
data hyper-cleaning via $\min_{x\in\R^{d_x}} H(x):=f(x,y^*(x))$, where $y^*(x)$ minimizes a
$\mu$-strongly convex lower-level objective $g(x,y)$. Implicit differentiation evaluates
$\nabla H(x)$ by solving $H^*(x)z^*(x)=\nabla_2 f(x,y^*(x))$ for an adjoint vector $z^*(x)$ and
assembling Hessian- and Jacobian-vector products \citep{ghadimi18bsa,ji21stocbio}. Single-loop
methods update $(x,y,z)$ concurrently and reach minimax-optimal sample complexity with variance
reduction, achieving $O(N+\sqrt N\epsilon^{-1})$ in finite sums of size $N=n+m$ and
$O(\epsilon^{-1.5})$ in expectation \citep{spaba,pnpbo}. However, reverse-mode second-order
products retain the autodiff graph of $\nabla_y g$ in memory, causing a $2.4$--$3.9\times$ slowdown
and $2.8$--$6.8\times$ memory overhead on large neural networks (\Cref{sec:exp-dnn}).

Replacing second-order products with directional finite differences
$\Psi^\delta(u,z)=(\nabla_y g(x,y+\delta z)-\nabla_y g(x,y))/\delta$ where $u=(x,y)$ yields a
Hessian-free single-loop template, yet prior theory leaves two bottlenecks unresolved:
\begin{enumerate}[leftmargin=1.5em,itemsep=1pt,topsep=1.5pt]
\item \textbf{Prohibitive difference steps.} Viewing $\Psi^\delta$ as a noisy perturbation of the
exact product induces singular $O(L_1/\delta)$ Lipschitz bounds, while tracking exact directions in
FdeHBO \citep{fdehbo} injects linear $O(\delta)$ bias per step, forcing $\delta\lesssim\epsilon$ and
$\delta\lesssim\epsilon^{1.5}$ in its proof. At $\epsilon=10^{-7}$, $\epsilon^{1.5}\approx
3\times 10^{-11}$ collapses under \texttt{float32} roundoff, whereas practice succeeds near $10^{-2}$.
\item \textbf{Severe condition-number scaling.} No single-loop finite-difference solver attains the
logarithm-free finite-sum rate $O(N+\sqrt N\epsilon^{-1})$, and Euclidean distance potentials
$\norm{y_k-y^*_k}^2$, $\norm{z_k-z^*_k}^2$ inflate single-loop bounds to $\kappa^{12}$--$\kappa^{24}$
\citep{spaba,pnpbo,fdehbo}.
\end{enumerate}

We resolve both bottlenecks via \emph{exact surrogate tracking} and \emph{four-part Lyapunov
decomposition}. Projecting $z$ onto $\cB_R=\{z:\norm z\le R\}$ turns $\Psi_j^\delta(u,z)$ into an
unbiased evaluation of a smooth surrogate with $\delta$-independent Lipschitz moduli, removing
$\delta$ from variance-reduction recursions while isolating truncation bias $\bias_\delta$ to a
stationarity floor. We then build a four-part Lyapunov function combining $H(x_k)$, lower
function-value gap $\Phi_y(x,y)=g(x,y)-g(x,y^*(x))$, local-curvature quadratic potential
$\Phi_z(x,z)=\frac12(z-z^*(x))^\top H^*(x)(z-z^*(x))$, and a split-staleness estimator residual;
canceling coupled errors via telescoping sums sharply relaxes both $\kappa$ and $\delta$. Plugging
standard estimators into this template yields our FD-X algorithm suite (\Cref{tab:comparison}):
\begin{itemize}[leftmargin=1.4em,itemsep=1pt,topsep=1.5pt]
\item \textbf{Exact surrogate tracking and clipping necessity (\Cref{sec:theory-surrogate}).}
We prove $\cB_R$ clipping is necessary to prevent an $\Omega(\mu/\delta)$ Lipschitz blow-up and
establish $\delta$-free smoothness across $p$-th order finite-difference stencils.
\item \textbf{Four-part Lyapunov analysis and $\kappa^4$ scaling (\Cref{sec:theory-transfer}).}
Pairing $(\Phi_y,\Phi_z)$ with two-point projection optimality, implicit cancellation, and split
$(u,z)$-staleness cuts finite-sum complexity from $\kappa^{12}$ to $O(N+\sqrt N\kappa^4\epsilon^{-1})$,
expectation PAGE from $\kappa^{18}$ to $\kappa^7$, minibatch SOBA from $\kappa^{24}$ to
$\kappa^{10}$, and exact-HVP PnPBO identically to $\kappa^4$.
\item \textbf{FD-X suite, tight $\delta$ scaling, and roundoff window
(\Cref{sec:method,sec:theory-storm,sec:theory-tight}).}
We instantiate FD-SPABA, FD-SFFBA, FD-SAGA, FD-SRMBA, and FD-SOBA, cutting STORM from $\kappa^{18}$
to $\kappa^9$ and relaxing $\delta$ from $O(\epsilon^{1.5})$ to tight $\Theta(\sqrt\epsilon)$ for
$p=1$ and $\Theta(\epsilon^{1/4})$ for $p=2$, with hardware optimum $\delta_*=\Theta(\sqrt{\uroff})$.
\item \textbf{Empirical validation across scales (\Cref{sec:exp}).}
Clipped surrogates match exact HVP in TOST equivalence, follow $\delta^{-2}$ roundoff and
$\delta^2$ truncation laws, achieve $1.52$--$1.59\times$ speedup with $2.71$--$2.83\times$ less
memory at $d_y=102\,400$, and cut ResNet-18 CIFAR-10 memory $3.1\times$ at $2.3\times$ speedup.
\end{itemize}

\begin{table*}[t]
\centering
\caption{Single-loop and Hessian-free nonconvex-strongly-convex bilevel methods under
$\E\norm{\nabla H}^2\le\epsilon$ ($N=n+m$; $p$: stencil order; ``---'': not applicable or
unestablished; finite-sum $\kappa$ reported under warm $y_0$).}
\label{tab:comparison}
\footnotesize
\setlength{\tabcolsep}{3.2pt}
\begin{tabular}{@{}llllccc@{}}
\toprule
Method & Setting & Oracle & Loops & Sample Comp. & $\kappa$ Scaling & Step $\delta$\\
\midrule
SPABA / PnPBO \citep{spaba,pnpbo} & Fin.\ sum & Exact HVP & 1 & $O(N+\sqrt N\epsilon^{-1})$ & $\kappa^{12}\to\kappa^4$ & ---\\
SABA \citep{dagreou22} & Fin.\ sum & Exact HVP & 1 & $O(N+N^{2/3}\epsilon^{-1})$ & $O(\kappa^9)$ & ---\\
PZOBO \citep{sow22pzobo} & Exp. & FD ($K$ inner) & 2 & $\tilde O(\epsilon^{-2})$ & $\mathrm{poly}(\kappa)$ & $O(\sqrt\epsilon)$\\
FdeHBO \citep{fdehbo} & Exp. & Central FD & 1 & $\tilde O(\epsilon^{-1.5})$ & $\kappa^{18}$ & $\lesssim\epsilon$ ($\epsilon^{1.5}$)\\
HJFBiO \citep{hjfbio} & Det. & Central FD & 1 & $O(\epsilon^{-1})$ & $\mathrm{poly}(\kappa)$ & $O(\sqrt\epsilon)$\\
F2SA \citep{f2sa} & Exp. & First-order & 2 & $\tilde O(\epsilon^{-2.5})$ & $\mathrm{poly}(\kappa)$ & ---\\
F2BA \citep{chen25f2ba} & Det.\ / Exp. & First-order & 2 & $\tilde O(\epsilon^{-1})$ / $\tilde O(\epsilon^{-2})$ & $\kappa^4$ / $\mathrm{poly}(\kappa)$ & ---\\
BOME \citep{liu22bome} & Det. & First-order & 2 & $\tilde O(\epsilon^{-3})$ & $\mathrm{poly}(\kappa)$ & ---\\
SICBO \citep{sicbo} & Fin.\ sum & First-order & 2 & $\tilde O(N+\sqrt N\epsilon^{-1})$ & $\kappa^{3.5}$ & ---\\
SICO \citep{chen26sico} & Exp. & First-order & 1 & $O(\epsilon^{-2})$ & $\mathrm{poly}(\kappa)$ & ---\\
\midrule
\textbf{FD-SPABA / FD-SFFBA (Ours)} & Fin.\ sum & $p$-FD & 1 & $O(N+\sqrt N\epsilon^{-1})$ & $\kappa^4$ & $\Theta(\epsilon^{1/(2p)})$\\
\textbf{FD-SAGA (Ours)} & Fin.\ sum & $p$-FD & 1 & $O(N+N^{2/3}\epsilon^{-1})$ & $\kappa^4$ & $\Theta(\epsilon^{1/(2p)})$\\
\textbf{Gen.\ FD-SPABA (Ours)} & Exp. & $p$-FD & 1 & $O(\epsilon^{-1.5})$ & $\kappa^7$ & $\Theta(\epsilon^{1/(2p)})$\\
\textbf{FD-SRMBA (Ours)} & Exp. & $p$-FD & 1 & $\tilde O(\epsilon^{-1.5})$ & $\kappa^9$ & $\Theta(\epsilon^{1/(2p)})$\\
\textbf{FD-SOBA (Ours)} & Exp. & $p$-FD & 1 & $O(\epsilon^{-2})$ & $\kappa^{10}$ & $\Theta(\epsilon^{1/(2p)})$\\
\bottomrule
\end{tabular}
\end{table*}

\section{Problem Setting and Related Work}\label{sec:setup}

We study unconstrained nonconvex-strongly-convex bilevel optimization
\begin{equation}\label{eq:blo}
\min_{x\in\R^{d_x}} H(x){:=}f(x,y^*(x)),\ \ y^*(x){:=}\arg\min_{y\in\R^{d_y}} g(x,y),
\end{equation}
under two stochastic regimes: the finite-sum setting $f(x,y)=\frac1n\sum_{i=1}^n F_i(x,y)$ and
$g(x,y)=\frac1m\sum_{j=1}^m G_j(x,y)$ with $N:=n+m$, and the expectation setting
$f(x,y)=\E_\xi[F(x,y;\xi)]$ and $g(x,y)=\E_\zeta[G(x,y;\zeta)]$. Writing $u:=(x,y)$, we stack the
lower-level second-order blocks into
$M(u):=\partial_y\nabla g(u)=[\nabla_{12}^2 g(u),\,\nabla_{22}^2 g(u)]^\top\in\R^{(d_x+d_y)\times d_y}$,
with sample counterparts $M_j(u)$ or $M_\zeta(u)$. Defining $H^*(x):=\nabla_{22}^2 g(x,y^*(x))$ and
the adjoint solution $z^*(x):=H^*(x)^{-1}\nabla_2 f(x,y^*(x))$, implicit differentiation gives
$\nabla H(x)=\nabla_1 f(x,y^*(x))-\nabla_{12}^2 g(x,y^*(x))z^*(x)$. At any iterate $(u,z)$, the
exact second-order product $\Phi(u,z):=M(u)z\in\R^{d_x+d_y}$ induces three block update directions:
\begin{equation}\label{eq:exact-dir}
\begin{aligned}
D^x(u,z)&:=\nabla_1 f(u)-[\Phi(u,z)]_x,\quad D^y(u):=\nabla_2 g(u),\\
D^z(u,z)&:=[\Phi(u,z)]_y-\nabla_2 f(u),
\end{aligned}
\end{equation}
where $[\cdot]_x\in\R^{d_x}$ and $[\cdot]_y\in\R^{d_y}$ extract the upper and lower coordinates. At
equilibrium $(y^*(x),z^*(x))$, $D^y$ and $D^z$ vanish while $D^x$ equals $\nabla H(x)$.

\begin{assumption}[Upper regularity]\label{as:f}
$\nabla f$ is $L_f$-Lipschitz continuous, $\norm{\nabla_2 f(x,y^*(x))}\le C_f$ for all $x$, and
$H^*:=\inf_x H(x)>-\infty$.
\end{assumption}

\begin{assumption}[Lower strong convexity and Hessian smoothness]\label{as:g}
$g(x,\cdot)$ is $\mu$-strongly convex for every $x$, $\nabla g$ is $L_1$-Lipschitz, and
$\nabla^2 g$ is $L_2$-Lipschitz, with condition number $\kappa:=L_1/\mu\ge 1$.
\end{assumption}

\begin{assumption}[Finite-sum smoothness]\label{as:ms}
In the finite-sum setting, $\{\nabla F_i\}$ are mean-squared $L_f$-Lipschitz, while
$\{\nabla G_j\}$ and $\{\nabla^2 G_j\}$ are mean-squared $L_1$- and $L_2$-Lipschitz; memory-table
estimators ZeroSARAH and SAGA assume these moduli hold per component $i,j$.
\end{assumption}

\begin{assumption}[Expectation smoothness and variance]\label{as:exp}
In the expectation setting, $\nabla F(\cdot;\xi)$, $\nabla G(\cdot;\zeta)$, and
$\nabla^2 G(\cdot;\zeta)$ are unbiased with variances bounded by $\sigma_f^2$, $\sigma_1^2$, and
$\sigma_2^2$, and satisfy mean-squared $L_f$-, $L_1$-, and $L_2$-Lipschitz continuity under sample
reuse.
\end{assumption}

To compare $\kappa$-exponents uniformly across methods, we adopt the standard normalization
$L_f=L_1=L_2=C_f=1$, $\mu=1/\kappa\le 1$, and $R=C_f/\mu=\kappa$.

\paragraph{Related work.}
Double-loop bilevel solvers approximate $y^*(x)$ and $z^*(x)$ through inner optimization loops
\citep{ghadimi18bsa,grazzi20,ji21stocbio,hong23ttsa,ji22loops,arbel22amigo}. Single-loop exact-HVP
methods update $(x,y,z)$ jointly via double momentum in MRBO and SUSTAIN
\citep{yang21mrbo,khanduri21sustain}, minibatch and SAGA estimators in SOBA and SABA
\citep{dagreou22,dagreou24}, PAGE in SPABA achieving $O(N+\sqrt N\epsilon^{-1})$ \citep{spaba}, and
plug-and-play error recursions in PnPBO with $\kappa^{12}$ scaling \citep{pnpbo}; cubic-Newton
methods FSBA and LFSBA target deterministic second-order stationarity \citep{yang26fsba}, whereas
we seek scalable Hessian-free stochastic first-order stationarity.

Among HVP-free methods, PZOBO uses double-loop zero-order steps \citep{sow22pzobo}, HJFBiO
analyzes deterministic central differences \citep{hjfbio}, and FdeHBO couples STORM with central
differences \citep{fdehbo} alongside fresh-sample and higher-order variants
\citep{mrtfd,minimaxcost,closinggap}; however, prior stochastic finite-difference theory lacks
finite-sum variance reduction, imposes $\delta\lesssim\epsilon^{1.5}$ in STORM, and incurs
$\kappa^{18}$ scaling. Penalty and value-function reformulations
\citep{liu22bome,f2sa,kwon24penalty,chen25f2ba,chen25f2sap,sicbo,gu26sgha,chen26sico,zhang26decpl,ma26fab}
avoid second-order products via auxiliary lower-level copies or growing penalties, but finite-sum
variants such as SICBO remain double-loop with logarithmic factors and componentwise strong
convexity. Finally, our $(N,\epsilon)$-optimal bounds \citep{zhougu,arjevani,peng} complement the
$\kappa$-dependent first-order lower bounds $\Omega(\kappa^{3/2}\epsilon^{-1})$ and
$\Omega(\kappa^{5/2}\epsilon^{-2})$ of \citet{ji26lb}.

\section{Surrogate-Tracking Single-Loop Framework and FD-X Suite}\label{sec:method}

To replace $\Phi_j(u,z)=M_j(u)z$ in \eqref{eq:exact-dir} without retaining second-order autodiff
graphs, two design choices govern our single-loop framework:
\begin{enumerate}[leftmargin=1.5em,itemsep=1pt,topsep=1.5pt]
\item \textbf{Auxiliary ball clipping.} Since $\norm{z^*(x)}\le C_f/\mu$, we fix $R\ge C_f/\mu$ and
project $z_k$ onto $\cB_R:=\{z\in\R^{d_y}:\norm z\le R\}$ each step to keep the surrogate smooth as
$\delta\to 0$ (\Cref{sec:theory-surrogate}).
\item \textbf{Exact surrogate tracking.} For step $\delta>0$ and sample $j$ or $\zeta$, the
forward-difference surrogate is
\begin{equation}\label{eq:Psi}
\begin{aligned}
\Psi_j^\delta(u,z)
&:=\frac{\nabla G_j(x,y+\delta z)-\nabla G_j(x,y)}{\delta}\\
&=\int_0^1 M_j(x,y+t\delta z)z\,dt,
\end{aligned}
\end{equation}
using two first-order gradient calls with zero graph retention. Central differences ($p=2$) and
$p$-th order stencils with $\sum_s w_s=0$, $\sum_s w_s t_s=1$, and $\sum_s w_s t_s^q=0$
($2\le q\le p$) take the form
\begin{equation}\label{eq:Psi-stencil}
\begin{aligned}
\Psi_j^{c,\delta}(u,z)&:=\frac{\nabla G_j(x,y+\delta z)-\nabla G_j(x,y-\delta z)}{2\delta},\\
\Psi_j^{\delta,(p)}(u,z)&:=\frac{1}{\delta}\sum_{s=1}^S w_s\nabla G_j(x,y+t_s\delta z).
\end{aligned}
\end{equation}
Replacing $\Phi_j$ in \eqref{eq:exact-dir} with $\Psi_j^\theta$ defines sample surrogate directions
$\Dt^x_{i,j}(u,z):=\nabla_1 F_i(u)-[\Psi_j^\theta(u,z)]_x$, $\Dt^y_j(u):=\nabla_2 G_j(u)$, and
$\Dt^z_{i,j}(u,z):=[\Psi_j^\theta(u,z)]_y-\nabla_2 F_i(u)$ with means $(\Dt^x,\Dt^y,\Dt^z)$, which
our estimators track directly as unbiased targets.
\end{enumerate}

\begin{algorithm}[t]
\caption{Surrogate-Tracking Single-Loop Framework (FD-PnPBO)}
\label{alg:fd}
\begin{algorithmic}[1]
\State \textbf{Input:} $(x_0,y_0,z_0)$ with $z_0\in\cB_R$, step sizes $\{\alpha_k,\beta_k,\gamma_k\}$,
radius $R\ge C_f/\mu$, parameter $\theta$ (e.g.\ $\delta$), estimators $(\mathsf A,\mathsf B,\mathsf C)$.
\For{$k=0,1,\dots,K-1$}
\State Update $v^x_k=\mathsf A_k(\Dt^x;\theta)$, $v^y_k=\mathsf B_k(\Dt^y)$, and
$v^z_k=\mathsf C_k(\Dt^z;\theta)$ via shared minibatches and $\Psi^\theta_j(u_k,z_k)$.
\State $x_{k+1}\gets x_k-\alpha_k v^x_k$;\quad $y_{k+1}\gets y_k-\beta_k v^y_k$;\quad
$z_{k+1}\gets \Pi_{\cB_R}(z_k-\gamma_k v^z_k)$
\EndFor
\State \textbf{Output:} $\hat x$ sampled uniformly from $\{x_0,\dots,x_{K-1}\}$.
\end{algorithmic}
\end{algorithm}

Sharing the two evaluations $(x_k,y_k)$ and $(x_k,y_k\pm\delta z_k)$ across $\Dt^x$ and $\Dt^z$,
standard estimators plug directly into \Cref{alg:fd} to form the \textbf{FD-X} suite:
\begin{itemize}[leftmargin=1.4em,itemsep=1pt,topsep=1.5pt]
\item \textbf{FD-SPABA (PAGE):} refreshes full directions with probability $p$ and otherwise updates
$v^E_{k+1}=v^E_k+\Dt^E_{k+1;I_k,J_k}-\Dt^E_{k;I_k,J_k}$ on batch $b$, or refresh batch $\tau'$ in
expectation (\textbf{Gen.\ FD-SPABA}).
\item \textbf{FD-SFFBA (ZeroSARAH):} maintains an $O(N)$-slot gradient table with weight
$\bar\rho=b/(2N)$ and zero full passes after $k=0$.
\item \textbf{FD-SAGA (SAGA):} maintains component tables initialized at $k=0$ and updates sampled
slots $I_k,J_k$ with $b\in[\lceil N^{2/3}\rceil,N]$.
\item \textbf{FD-SRMBA (STORM):} updates $v^E_{k+1}=\Dt^E_{k+1;\xi,\zeta}+(1-\rho_{k+1})
(v^E_k-\Dt^E_{k;\xi,\zeta})$ with $\alpha_k\propto(w+k)^{-1/3}$ and $\rho_k\propto\alpha_k^2$.
\item \textbf{FD-SOBA (Minibatch):} sets $v^E_k=\Dt^E_{k;I_k,J_k}$ without memory tables.
\end{itemize}

\paragraph{Deep-network guidelines.}
For deep networks $y$, four practices preserve smooth surrogate tracking: (1) smooth $C^2$
activations such as SiLU instead of ReLU; (2) sample-independent GroupNorm; (3) shared minibatches,
dropout masks, and upper-level passes across perturbed calls in \texttt{float32}; and (4) memoryless
FD-SOBA on nonconvex lower levels where gradient tables grow stale \citep{defazio19}.

\section{Theoretical Analysis}\label{sec:theory}

\begin{figure*}[t]
\centering
\includegraphics[width=\textwidth]{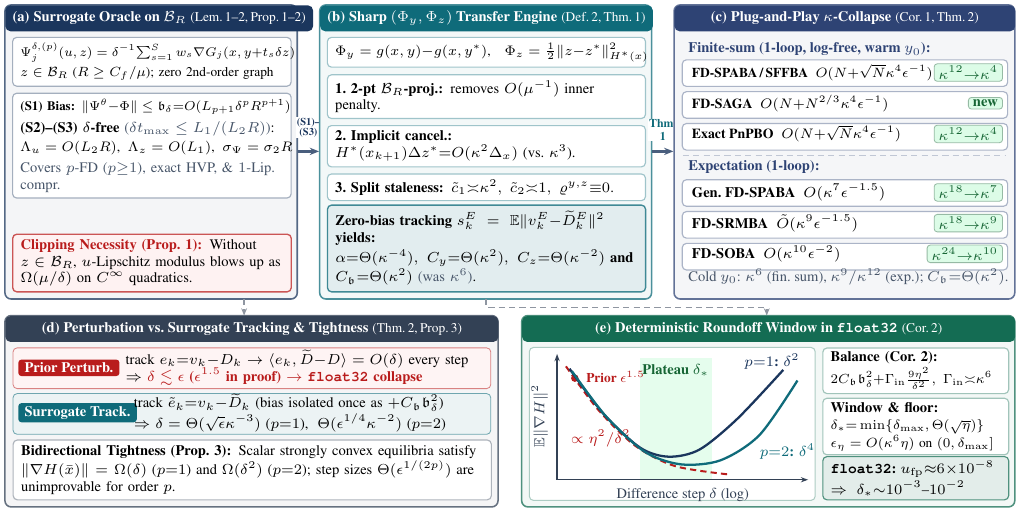}
\caption{Overview of our theoretical framework: (a) $\delta$-free surrogate smoothness on $\cB_R$
versus $\Omega(\mu/\delta)$ unclipped blow-up; (b) the four-part Lyapunov transfer engine combining
$H$, $\Phi_y$, $\Phi_z$, and split $(u,z)$-staleness; (c) condition-number improvements across
FD-X families; (d) surrogate versus perturbation tracking and $p$-th order tightness; and (e) the
\texttt{float32} roundoff window $\delta_*$.}
\label{fig:twoviews}
\end{figure*}

\paragraph{Proof roadmap.}
To bound $\min_{0\le k<K}\E\norm{\nabla H(x_k)}^2$ without $\delta$-dependent variance recursions or
inflated $\kappa$ exponents (\Cref{fig:twoviews}), we first show on $\cB_R$ that sample quotients
are unbiased evaluations of a smooth surrogate with $\delta$-free Lipschitz moduli
(\Cref{sec:theory-surrogate}). We then analyze the four-part Lyapunov function
\begin{equation}\label{eq:lyap-overview}
\cL_k:=\E H(x_k)+C_y\E\Phi_y(x_k,y_k)+C_z\E\Phi_z(x_k,z_k)+\mathcal R_k,
\end{equation}
combining upper objective $H$, lower function-value gap $\Phi_y$, local-curvature quadratic
potential $\Phi_z$, and estimator residual $\mathcal R_k$. Choosing $(\alpha,\beta,\gamma)$ so
coupled errors and step displacements cancel upon telescoping yields a clean stationarity bound that
determines $(\alpha,\beta,\gamma,\delta)$ across all FD-X algorithms (\Cref{sec:theory-transfer,sec:theory-storm,sec:theory-tight}); proofs appear in \Cref{app:surrogate,app:lyap,app:transfer,app:storm,app:tight,app:inexact}.

\subsection{Exact Surrogate Tracking and Clipping Necessity}\label{sec:theory-surrogate}

Measuring estimator error against $\Phi(u,z)$ makes finite differences biased and triggers singular
$O(L_1/\delta)$ Lipschitz bounds from $\nabla G_j$. Viewing $\Psi_j^\delta$ on $\cB_R$ via
\eqref{eq:Psi} instead renders sample queries unbiased for $\Psi^\delta$ with bounded truncation
bias and $\delta$-free smoothness.

\begin{lemma}[Uniform truncation bias]\label{lem:bias}
Under \Cref{as:g}, for all $u=(x,y)$ and $z\in\cB_R$,
$\norm{\Psi^\delta(u,z)-\Phi(u,z)}\le\bias_\delta:=\frac12 L_2\delta R^2$, whence
$\norm{\Dt^x(u,z)-D^x(u,z)}\le\bias_\delta$ and $\norm{\Dt^z(u,z)-D^z(u,z)}\le\bias_\delta$.
\end{lemma}

\begin{lemma}[$\delta$-free mean-squared smoothness]\label{lem:lip}
Under \Cref{as:ms}, or \Cref{as:exp} with $\E_\zeta$ replacing $\frac1m\sum_j$, for all $u,u'$, all
$z,z'\in\cB_R$, and all $0<\delta\le L_1/(L_2 R)$,
\begin{multline*}
\frac1m\sum_{j=1}^m\norm{\Psi_j^\delta(u,z)-\Psi_j^\delta(u',z')}^2\\
\le 4L_2^2R^2\norm{u-u'}^2+4L_1^2\norm{z-z'}^2.
\end{multline*}
\end{lemma}

Restricting $z$ to $\cB_R$ is structurally necessary for \Cref{lem:lip}: without clipping, the
surrogate suffers an $\Omega(\mu/\delta)$ Lipschitz blow-up even on $C^\infty$ scalar instances.

\begin{proposition}[Necessity of $\cB_R$ clipping]\label{prop:clip}
For any $\mu,L_2>0$, there exists a deterministic scalar $C^\infty$ function $g(x,y)$ with
$\mu\le g_{yy}\le 2\mu$ and $L_2$-Lipschitz Hessian such that for every $\delta>0$, setting
$z=\frac{\mu}{L_2\delta}$ yields
$\sup_{u\neq u'}\norm{\Psi^\delta(u,z)-\Psi^\delta(u',z)}/\norm{u-u'}\ge\frac{\mu\tanh(2)}{2\delta}$.
\end{proposition}

\begin{definition}[Surrogate-exact second-order oracle]\label{def:surrogate}
A sample map $\Psi^\theta_j:\R^{d_x+d_y}\times\cB_R\to\R^{d_x+d_y}$, or $\Psi^\theta_\zeta$, with
mean $\Psi^\theta$ is \emph{surrogate-exact} with bias $\bias(\theta)\ge 0$, $\theta$-free moduli
$(\Lambda_u,\Lambda_z)$, and variance $\sigma_\Psi\ge 0$ if for all $u,u'$ and $z,z'\in\cB_R$:
\textup{(S1)} $\norm{\Psi^\theta(u,z)-\Phi(u,z)}\le\bias(\theta)$;
\textup{(S2)} $\E_j\norm{\Psi_j^\theta(u,z)-\Psi_j^\theta(u',z')}^2\le\Lambda_u^2\norm{u-u'}^2+\Lambda_z^2\norm{z-z'}^2$, holding componentwise as \textup{(S2$'$)} for memory tables; and
\textup{(S3)} $\E_\zeta\norm{\Psi_\zeta^\theta(u,z)-\Psi^\theta(u,z)}^2\le\sigma_\Psi^2$.
\end{definition}

\begin{proposition}[Surrogate-exact instances]\label{prop:instances}
Under \Cref{as:g,as:ms,as:exp} with $0<\delta\le L_1/(L_2R)$: \textup{(a)} exact products satisfy
\Cref{def:surrogate} with $\bias=0$, $(\Lambda_u,\Lambda_z)=(\sqrt2 L_2R,\sqrt2 L_1)$, and
$\sigma_\Psi=\sigma_2 R$; \textup{(b)} forward differences satisfy $\bias=\frac12 L_2\delta R^2$,
$(2L_2R,2L_1)$, and $\sigma_2 R$; \textup{(c)} central differences ($p=2$) under $L_3$-Lipschitz
$\nabla^3 g$ achieve $\bias=\frac16 L_3\delta^2 R^3$ with $(2L_2R,2L_1)$ and $\sigma_2 R$;
\textup{(d)} any $p$-th order stencil \eqref{eq:Psi-stencil} under $L_{p+1}$-Lipschitz
$\partial_y^p\nabla g$ achieves $\bias=O(L_{p+1}\delta^p R^{p+1})$ with $O(L_2R,L_1)$; and
\textup{(e)} any $1$-Lipschitz map $T_\theta(\Phi_j)$ with bias $\tau(\theta)$ satisfies
$(\tau(\theta),\sqrt2 L_2R,\sqrt2 L_1,\sigma_2 R)$.
\end{proposition}

\subsection{Four-Part Lyapunov Decomposition and \texorpdfstring{$\kappa^4$}{kappa4} Transfer}\label{sec:theory-transfer}

Write $Y_k:=\E\norm{y_k-y^*_k}^2$, $Z_k:=\E\norm{z_k-z^*_k}^2$,
$\Delta_u^2:=\norm{x_{k+1}-x_k}^2+\norm{y_{k+1}-y_k}^2$, $\Delta_z^2:=\norm{z_{k+1}-z_k}^2$, and
$s^E_k:=\E\norm{v^E_k-\Dt^E_k}^2$. Unlike Euclidean potentials $\norm{y_k-y^*_k}^2$ and
$\norm{z_k-z^*_k}^2$ that pay extra $1/\mu$ factors and $L_{z^*}=\Theta(\kappa^3)$ bounds to reach
$\kappa^{12}$ \citep{spaba,pnpbo}, the four parts of \eqref{eq:lyap-overview} interlock cleanly:
\begin{enumerate}[leftmargin=1.5em,itemsep=1pt,topsep=1.5pt]
\item \textbf{Outer descent (\Cref{lem:reg}).} Smoothness of $H$ under surrogate tracking yields
$-\frac{\alpha}{2}\E\norm{\nabla H(x_k)}^2-\frac{1}{4\alpha}\E\Delta_x^2$, isolating bias to
$+4\alpha\bias^2$ while leaving $\delta$-free errors $Y_k,Z_k,s^x_k$.
\item \textbf{Lower potential $\Phi_y$ (\Cref{lem:phiy}).} Tracking $\Phi_y(x,y):=g(x,y)-g(x,y^*(x))$
contributes $-\frac38\mu^2\beta Y_k-\frac{1}{8\beta}\E\Delta_y^2$ with $x$-drift
$D_{yx}(\beta):=\frac{2L_1^2}{\mu^2\beta}+2L_1^2\beta+\frac{L_1 L_{y^*}}{2}=\Theta(\kappa^2)$.
\item \textbf{Auxiliary quadratic potential $\Phi_z$ (\Cref{lem:phiz}).} Tracking
$\Phi_z(x,z):=\frac12(z-z^*(x))^\top H^*(x)(z-z^*(x))$ supplies
$-\frac{1}{16}\mu^2\gamma Z_k-\frac{3}{16\gamma}\E\Delta_z^2$ and cuts $x$-drift from $\kappa^8$ to
$D_{zx}(\gamma):=\frac{8(L_{H^*}R+M_{z^*})^2}{\mu^2\gamma}+\frac12 L_{z^*}M_{z^*}=\Theta(\kappa^6)$,
with $L_{H^*}=L_2(1+L_{y^*})$ and $M_{z^*}=(L_f+L_2R)(1+L_{y^*})$: two-point optimality of
$z_{k+1}$ at $z_k$ and $(1-\mu\gamma)z_k+\mu\gamma z^*_k$ removes an $O(1/\mu)$ inner error penalty,
while $H^*(x_{k+1})(z^*_k-z^*_{k+1})=(H^*(x_{k+1})-H^*(x_k))z^*_k+\nabla_2 f(x_k,y^*_k)-\nabla_2 f(x_{k+1},y^*_{k+1})=O(\kappa^2\Delta_x)$ bypasses $L_{z^*}=\Theta(\kappa^3)$.
\item \textbf{Estimator residual $\mathcal R_k$ (\Cref{def:interface}).} To cancel $+w_E s^E_k$
across estimators, $\mathcal R_k$ pairs $s^E_k$ with table staleness for SAGA and ZeroSARAH,
splitting $u$-staleness $\varrho^{E,u}_k$ ($\tilde c_1:=2(L_f^2+\Lambda_u^2)\asymp\kappa^2$) from
$z$-staleness $\varrho^{E,z}_k$ ($\tilde c_2:=2\Lambda_z^2\asymp 1$) so $\Delta_z^2$ avoids
$\kappa^2$ inflation.
\end{enumerate}

\begin{definition}[Split-staleness estimator interface]\label{def:interface}
Given weights $w_x,w_y,w_z>0$, estimators $(\mathsf A,\mathsf B,\mathsf C)$ satisfy the interface
with $(\Omega_1,\Omega_2,\Omega_B)$ and $\bar\Delta\ge 0$ if there exist $\phi_E,\lambda_E\in[0,1)$,
sequences $\varrho^{E,u}_k,\varrho^{E,z}_k\ge 0$, constants
$\pi_E,\tau_{E,r},\hat\pi_{E,r},\Delta_E\ge 0$, and weights $A_E,A'_{E,r}\ge 0$, with
$\varrho^{y,z}_k\equiv 0$ and $\tau_{y,z}=\hat\pi_{y,z}=A'_{y,z}=0$, such that
\begin{align*}
s^E_{k+1}&\le\phi_E s^E_k+\pi_E Q^E_k+\tau_{E,u}\varrho^{E,u}_k+\tau_{E,z}\varrho^{E,z}_k+\Delta_E,\\
\varrho^{E,r}_{k+1}&\le\lambda_E\varrho^{E,r}_k+\hat\pi_{E,r}\E\Delta_r^2,
\end{align*}
for $r=u$ ($E\in\{x,y,z\}$) and $r=z$ ($E\in\{x,z\}$), with
$Q^E_k:=\tilde c_1\E\Delta_u^2+\tilde c_2\E\Delta_z^2$ for $E\in\{x,z\}$,
$Q^y_k:=L_1^2\E\Delta_u^2$, $A_E(\phi_E-1)\le -w_E$, $A_E\tau_{E,r}+A'_{E,r}(\lambda_E-1)\le 0$,
$(A_E\pi_E\tilde c_1+A'_{E,u}\hat\pi_{E,u})/w_E\le\Omega_1$,
$(A_E\pi_E\tilde c_2+A'_{E,z}\hat\pi_{E,z})/w_E\le\Omega_2$ for $E\in\{x,z\}$,
$(A_y\pi_y L_1^2+A'_{y,u}\hat\pi_{y,u})/w_y\le\Omega_B$, and $\bar\Delta:=\sum_E A_E\Delta_E$.
\end{definition}

Intuitively, \Cref{def:interface} acts as a black-box plug-in template across estimator families:
table-free methods such as PAGE and Minibatch set $\varrho^{E,r}_k\equiv 0$ and $A'_{E,r}=0$, while
memory-table methods SAGA and ZeroSARAH choose $A'_{E,r}$ so table decay $(\lambda_E-1)\varrho^{E,r}_k$
cancels $+A_E\tau_{E,r}\varrho^{E,r}_k$. In all cases, $\mathcal R_{k+1}-\mathcal R_k$ contributes
$-w_E s^E_k$ to cancel the variances from Parts 1--3 and emits only step displacements weighted by
$(\Omega_1,\Omega_2,\Omega_B)$ plus noise $\bar\Delta$.

\begin{theorem}[Sharp Transfer Theorem]\label{thm:transfer}
Under \Cref{as:f,as:g}, suppose the oracle satisfies \textup{(S1)} with bias $\bias$ and the
estimators satisfy \Cref{def:interface} with $w_x=\alpha$, $w_y=\frac{C_y\beta}{2}$,
$w_z=\frac{9C_z\gamma}{2}$, and $\mathcal R_k=\sum_E(A_E s^E_k+A'_{E,u}\varrho^{E,u}_k+A'_{E,z}\varrho^{E,z}_k)$.
Set $c_1:=L_f^2+L_2^2 R^2$, $c_2:=L_1^2$,
$\Upsilon_u:=(\alpha+\frac92 C_z\gamma)\Omega_1+\frac12 C_y\beta\Omega_B$, and
$\Upsilon_z:=(\alpha+\frac92 C_z\gamma)\Omega_2$. If $\beta,\gamma\le\frac{1}{2L_1}$,
$\alpha\le\frac{1}{2L_H}$, and
\begin{gather*}
4c_1\alpha+9c_1 C_z\gamma\le\tfrac38 C_y\mu^2\beta,\qquad
4c_2\alpha\le\tfrac{1}{16}C_z\mu^2\gamma,\\
C_y D_{yx}(\beta)+C_z D_{zx}(\gamma)+\Upsilon_u\le\tfrac{1}{4\alpha},\\
\Upsilon_u\le\tfrac{C_y}{8\beta},\qquad
\Upsilon_z\le\tfrac{3C_z}{16\gamma},
\end{gather*}
then $\cL_k$ in \eqref{eq:lyap-overview} satisfies, with $C_\bias:=8+\frac{9C_z\gamma}{\alpha}$ and
for every $K\ge 1$,
\begin{equation}\label{eq:thm1-bound}
\min_{0\le k<K}\E\norm{\nabla H(x_k)}^2
\le\frac{2(\cL_0-H^*)}{K\alpha}+\frac{2\bar\Delta}{\alpha}+C_\bias\bias^2.
\end{equation}
\end{theorem}

The five inequalities in \Cref{thm:transfer} enforce nonpositivity of the coupled coefficients on
$Y_k$, $Z_k$, $\E\Delta_x^2$, $\E\Delta_y^2$, and $\E\Delta_z^2$ after summing Parts 1--4, leaving
$\cL_{k+1}-\cL_k\le -\frac{\alpha}{2}\E\norm{\nabla H(x_k)}^2+(4\alpha+\frac92 C_z\gamma)\bias^2+\bar\Delta$
to telescope directly into \eqref{eq:thm1-bound}. Crucially, the fifth condition requires
$\gamma\lesssim 1/\sqrt{\Omega_2}=\Theta(1)$ thanks to split $z$-staleness, while combining the
second and third conditions gives the outer step-size ceiling
$\alpha\lesssim\sqrt{\mu^2\gamma/D_{zx}(\gamma)}=\Theta(\kappa^{-4})$ from $D_{zx}(\gamma)=\Theta(\kappa^6)$.

\begin{corollary}[Plug-in FD-X complexities and hyperparameter scaling]\label{cor:kappa}
Verifying \Cref{def:interface} for PAGE ($b=\lceil\sqrt N\rceil$), ZeroSARAH
($b=\lceil\sqrt N\rceil$), SAGA ($b=\lceil N^{2/3}\rceil$), expectation PAGE
($\tau'=\Theta(\kappa^6/\epsilon)$, $b=\lceil\sqrt{\tau'}\rceil$), and Minibatch
($b=\Theta(\kappa^6/\epsilon)$) in \Cref{thm:transfer} admits $\beta,\gamma=\Theta(1)$,
$\alpha=\Theta(\kappa^{-4})$, $C_z=\Theta(\kappa^{-2})$, $C_y=\Theta(\kappa^2)$, and
$C_\bias=\Theta(\kappa^2)$, yielding \Cref{tab:kappa}. Setting $\delta=\Theta(\sqrt\epsilon\kappa^{-3})$
for $p=1$, or $\delta=\Theta(\epsilon^{1/4}\kappa^{-2})$ for $p=2$ with $L_3=O(1)$, ensures
$C_\bias\bias^2\le\epsilon/2$ and achieves logarithm-free $O(N+\sqrt N\kappa^4\epsilon^{-1})$
finite-sum complexity under warm start $\Phi_y(x_0,y_0)\le\kappa^{-2}$, and identically improves
exact-HVP PnPBO ($\bias=0$).
\end{corollary}

\begin{table}[t]
\centering
\caption{Condition-number exponents under prior Euclidean Lyapunov bounds versus our four-part
$\Phi_y+\Phi_z$ framework ($L_f=L_1=L_2=C_f=1$, $\mu=1/\kappa$, $R=\kappa$; warm $y_0$ uses one
$\epsilon$-free $O((m+\sqrt m\kappa)\log\kappa)$ lower-level solve at $x_0$).}
\label{tab:kappa}
\footnotesize
\setlength{\tabcolsep}{2.3pt}
\begin{tabular}{@{}lccc@{}}
\toprule
Method / Qty & Prior $\kappa$ & Warm $y_0$ & Cold $y_0$\\
\midrule
FD-SPABA & $\kappa^{12}$ ($\kappa^{13}$ cold $z_0$) & $\kappa^4$ & $\kappa^6$\\
FD-SFFBA & $\kappa^{12}$ ($\kappa^{13}$ cold $z_0$) & $\kappa^4$ & $\kappa^6$\\
FD-SAGA (new) & --- & $\kappa^4$ ($N^{2/3}$) & $\kappa^6$ ($N^{2/3}$)\\
Gen.\ FD-SPABA & $\kappa^{18}$ ($\kappa^{19}$ cold $z_0$) & $\kappa^7$ & $\kappa^9$\\
FD-SRMBA & $\kappa^{18}$ & $\kappa^9$ ($w{=}O(1)$) & $\kappa^9$\\
FD-SOBA & $\kappa^{24}$ ($\kappa^{25}$ cold $z_0$) & $\kappa^{10}$ & $\kappa^{12}$\\
\midrule
Bias coeff.\ $C_\bias$ & $\kappa^6$ & $\kappa^2$ & $\kappa^2$\\
Forward $\delta/\sqrt\epsilon$ & $\kappa^{-5}$ & $\kappa^{-3}$ & $\kappa^{-3}$\\
\bottomrule
\end{tabular}
\end{table}

\subsection{Single-Sample Momentum Branch: FD-SRMBA}\label{sec:theory-storm}

Combining the same first three Lyapunov blocks $(H,\Phi_y,\Phi_z)$ with a single-sample
recursive-momentum residual resolves FdeHBO's step-size gap \citep{fdehbo}: tracking $\Dt^E_k$
instead of $D^E_k$ eliminates linear $O(\delta)$ momentum drift (\Cref{fig:twoviews}d) and cuts
$\kappa^{18}$ to $\kappa^9$.

\begin{theorem}[Sharpened FD-SRMBA / FdeHBO convergence]\label{thm:storm}
Under \Cref{as:f,as:g,as:exp} and a surrogate-exact oracle, run FD-SRMBA with single-sample updates,
$\alpha_k=a(w+k)^{-1/3}$, $\beta_k=c_\beta\alpha_k$, $\gamma_k=c_\gamma\alpha_k$,
$\rho_k=c_\rho\alpha_k^2$, and time-invariant constants $(a,w,c_\beta,c_\gamma,c_\rho)$ in
\Cref{app:storm}. Then for every $K\ge 1$,
\begin{multline*}
\min_{0\le k<K}\E\norm{\nabla H(x_k)}^2
\le C_\bias\bias(\theta)^2\\
+\frac{2(\mathcal U_0-H^*)+4c_\rho^2\bar\sigma_\nu^2 a^3\big(1+\ln(1+\tfrac{K}{w})\big)}
{\tfrac32 a\big((w+K)^{2/3}-w^{2/3}\big)},
\end{multline*}
with $a=\Theta(\kappa^{-4})$, $w=O(1)$, $C_\bias=\Theta(\kappa^2)$, and $\bar\sigma_\nu^2=O(\kappa^{-2})$.
Choosing $\delta=\Theta(\sqrt\epsilon\kappa^{-3})$ for $p=1$, or $\Theta(\epsilon^{1/4}\kappa^{-2})$
for $p=2$ with $L_3=O(1)$, achieves $\tilde O(\kappa^9\epsilon^{-1.5})$ complexity for both warm and
cold $y_0$ with $\Phi_y(x_0,y_0)=O(1)$.
\end{theorem}

\subsection{Step-Size Tightness and Hardware Roundoff Window}\label{sec:theory-tight}

The isolated bias floor $C_\bias\bias^2$ in \eqref{eq:thm1-bound} makes our $\delta$ scaling
unimprovable at fixed order $p$, and determines the \texttt{float32} roundoff window;
$(N,\epsilon)$ minimax lower bounds appear in \Cref{app:tight}.

\begin{proposition}[Tightness of $\delta=\Theta(\epsilon^{1/2})$ and $\delta=\Theta(\epsilon^{1/4})$]\label{prop:tight}
Fix $\mu,L_2,C_f>0$. There exist deterministic scalar $\mu$-strongly convex bilevel instances
($d_x=d_y=1$, $m=n=1$) such that for any $R\ge C_f/\mu$ and sufficiently small $\delta$:
\textup{(a)} under forward differences ($p=1$), every surrogate equilibrium $(\bar x,\bar y,\bar z)$
satisfies $\bar y=y^*(\bar x)$, $\norm{\bar z}<R$, and
$\norm{\nabla H(\bar x)}\ge\frac{L_2\delta C_f^2}{30\mu^2}$, forcing $\delta=O(\sqrt\epsilon)$;
\textup{(b)} under central differences ($p=2$) with $\tilde L_3:=\min\{L_3,4L_2^2/\mu\}>0$, every
surrogate equilibrium satisfies $\norm{\nabla H(\bar x)}\ge\frac{4\tilde L_3\delta^2 C_f^3}{243\mu^3}$,
forcing $\delta=O(\epsilon^{1/4})$.
\end{proposition}

With unit roundoff $\uroff$, computed gradients satisfy $\norm{\widehat{\nabla F_i}(u)-\nabla F_i(u)}\le\eta$
and $\norm{\widehat{\nabla G_j}(u)-\nabla G_j(u)}\le\eta$ where $\eta\approx\uroff\Gamma_G$.
Propagating this non-smooth error through our Lyapunov bound balances $O(\delta^2)$ truncation
against $O(\eta^2/\delta^2)$ roundoff.

\begin{corollary}[Deterministic roundoff window]\label{cor:inexact}
Run FD-SPABA with the inexact gradients above, $0<\delta\le\delta_{\max}:=\min\{1,L_1/(L_2R)\}$, and
step sizes of \Cref{cor:kappa} scaled for $(2\Omega_1,2\Omega_2,4\Omega_B)$. With $w_x=\alpha$,
$w_z=\frac92 C_z\gamma$, and
$\Gamma_{\mathrm{in}}:=2C_\bias+\frac{16(w_x+w_z)}{\alpha}+\frac{2C_y\beta}{\alpha}=\Theta(\kappa^6)$,
\[
\min_{0\le k<K}\E\norm{\nabla H(x_k)}^2
\le\frac{2(\cL_0-H^*)}{K\alpha}+2C_\bias\bias_\delta^2+\Gamma_{\mathrm{in}}\frac{9\eta^2}{\delta^2}.
\]
Minimizing over $(0,\delta_{\max}]$ gives the optimal perturbation step
\[
\delta_*=\min\Big\{\delta_{\max},\,\big(18\Gamma_{\mathrm{in}}/C_\bias\big)^{1/4}\sqrt{\eta/(L_2R^2)}\Big\},
\]
scaling as $\Theta(\sqrt\eta)$ with residual floor $\epsilon_\eta=O(\kappa^6\eta)$ whenever the
unconstrained minimizer lies in $(0,\delta_{\max}]$.
\end{corollary}

In IEEE \texttt{float32} ($\uroff\approx 6\times 10^{-8}$), \Cref{cor:inexact} places $\delta_*\sim
10^{-3}$--$10^{-2}$, explaining why prior $\epsilon^{1.5}$ steps collapse under $\delta^{-2}$
roundoff while $\delta=\Theta(\sqrt\epsilon)$ stays inside the stable plateau.

\section{Experiments}\label{sec:exp}

We evaluate the FD-X suite across three regimes: strongly convex finite-sum benchmarks with
$\delta$-window and $\cB_R$-clipping ablations, a $d_y=102\,400$ strongly convex convolutional task,
and 11.2M-parameter ResNet-18 CIFAR-10 hyper-cleaning. Paired exact-HVP and FD runs share random
seeds, minibatches, and tuned step sizes; full protocols and statistical tables appear in
\Cref{app:exp-details}.

\subsection{Strongly Convex Benchmarks and Theoretical Ablations}\label{sec:exp-sc}

\textbf{Finite-difference surrogates match exact HVP within strict TOST equivalence across PAGE,
ZeroSARAH, and SAGA, obey our $\delta^{-2}$ roundoff and $\delta^2$ truncation laws, and require
$\cB_R$ clipping to prevent $10^7\times$ degradation.}

\begin{table}[t]
\centering
\caption{Strongly convex $\ell_2$-logistic benchmarks in \texttt{float32} over 10 seeds. ``Passes''
counts full-dataset equivalents over $N=n+m$ to reach $\norm{\nabla H}^2\le 10^{-7}$. $^\dagger$F2SA
stalls in high-loss plateaus; $^\ddagger$BOME fails to reach $10^{-7}$ within budget.}
\label{tab:sc}
\scriptsize
\setlength{\tabcolsep}{1.5pt}
\begin{tabular}{@{}lccccc@{}}
\toprule
Method & \multicolumn{3}{c}{\texttt{IJCNN1} (10 seeds)} & \texttt{a9a} & \texttt{Covtype}\\
& $\norm{\nabla H}^2$ & $H$ & Passes & $\norm{\nabla H}^2$ & $\norm{\nabla H}^2$\\
\midrule
SPABA (exact) & $2.2\times 10^{-8}$ & .205 & 3700 & $1.1\times 10^{-9}$ & $3.3\times 10^{-4}$\\
FD-SPABA ($p{=}1$) & $2.6\times 10^{-8}$ & .205 & 3920 & $1.0\times 10^{-9}$ & $3.3\times 10^{-4}$\\
FD-SPABA ($p{=}2$) & $2.5\times 10^{-8}$ & .205 & 4600 & $3.2\times 10^{-9}$ & ---\\
SFFBA (exact) & $2.6\times 10^{-8}$ & .205 & 3550 & $1.9\times 10^{-9}$ & $3.8\times 10^{-4}$\\
FD-SFFBA & $2.6\times 10^{-8}$ & .205 & 3550 & $2.1\times 10^{-9}$ & $3.6\times 10^{-4}$\\
SAGA (exact) & $2.6\times 10^{-8}$ & .205 & 1160 & $1.2\times 10^{-9}$ & $2.3\times 10^{-4}$\\
FD-SAGA & $2.8\times 10^{-8}$ & .205 & 710 & $1.2\times 10^{-9}$ & $2.3\times 10^{-4}$\\
FMBO (exact) & $3.7\times 10^{-8}$ & .214 & 9600 & --- & ---\\
FdeHBO & $4.5\times 10^{-8}$ & .213 & 12\,800 & $9.7\times 10^{-9}$ & $8.6\times 10^{-5}$\\
F2SA & $1.4\times 10^{-8}$ & .281$^\dagger$ & ---$^\dagger$ & $1.8\times 10^{-8\dagger}$ & $6.0\times 10^{-11}$\\
BOME & $3.5\times 10^{-6}$ & .213 & ---$^\ddagger$ & $2.2\times 10^{-6\ddagger}$ & $4.8\times 10^{-3}$\\
\bottomrule
\end{tabular}
\end{table}

\begin{figure}[t]
\centering
\includegraphics[width=\linewidth]{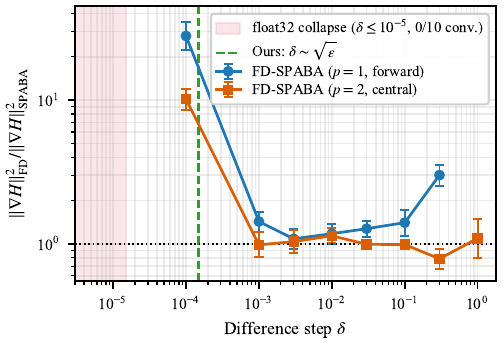}
\caption{Step-size sensitivity on \texttt{IJCNN1} across 10 seeds with 90\% confidence intervals:
forward differences ($p=1$) exhibit the predicted U-shaped $\delta^{-2}$ vs.\ $\delta^2$ curve,
central differences ($p=2$) remain unbiased through $\delta=1.0$, and both diverge at $10^{-5}$.}
\label{fig:delta}
\end{figure}

\begin{figure*}[t]
\centering
\includegraphics[width=0.78\textwidth]{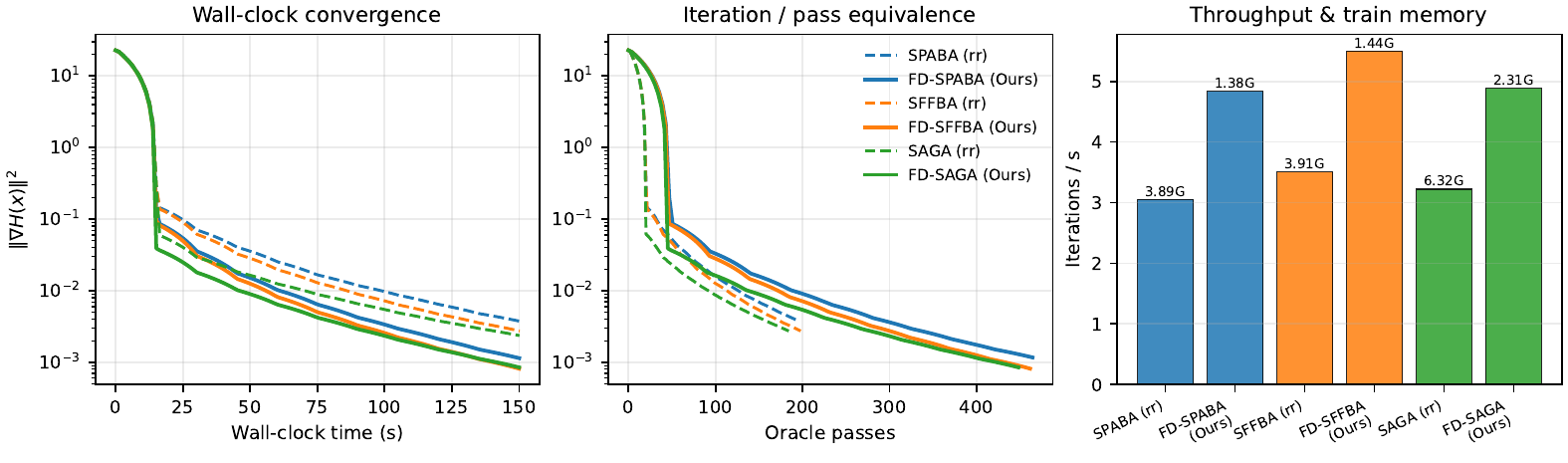}
\caption{High-dimensional strongly convex convolutional task ($d_y=102\,400$, $N=128$, 5 seeds on
NVIDIA L4, $150$\,s budget): FD-X solvers deliver $1.52$--$1.59\times$ higher throughput and
$2.71$--$2.83\times$ lower training memory than exact HVP.}
\label{fig:hd}
\end{figure*}

We benchmark $\ell_2$-logistic hyperparameter selection via \texttt{benchopt} on \texttt{IJCNN1},
\texttt{a9a}, and multi-class \texttt{Covtype} in \texttt{float32} (\Cref{tab:sc}). At
$\delta=10^{-2}$, FD-SPABA, FD-SFFBA, and FD-SAGA match exact HVP in stationarity and validation
loss while outperforming single-sample FdeHBO by up to $18\times$ in passes; using one minibatch per
step without full passes, FD-SAGA reaches $10^{-7}$ fastest ($12.7$\,s on \texttt{IJCNN1}; $2.0$\,s
on \texttt{a9a}). Conversely, BOME stalls above target stationarity, while F2SA gets trapped on
high-loss plateaus on \texttt{IJCNN1} and \texttt{a9a} and requires $3$--$7\times$ higher compute
time via ten inner steps per outer update on \texttt{Covtype}. Seed-paired TOST tests at margin
$M=1.25$ confirm statistical equivalence between FD and exact-HVP pairs (\Cref{app:exp-details}).

Sweeping $\delta$ on \texttt{IJCNN1} (\Cref{fig:delta}) validates \Cref{cor:kappa,cor:inexact}:
forward differences follow the U-shaped tradeoff between $O(\delta^{-2})$ roundoff and $O(\delta^2)$
truncation, central differences cut roundoff nearly $3\times$ at $10^{-4}$ and remain unbiased up to
$\delta=1.0$, and both diverge at $\delta=10^{-5}$ where prior $\epsilon^{1.5}$ theory operates. A
synthetic control at $z_0=200$ and $R=4$ further confirms \Cref{prop:clip}: $\cB_R$ projection
preserves descent across $[10^{-4},10^{-1}]$, whereas unclipped updates degrade stationarity by over
$10^7\times$ at $\delta=10^{-3}$ (\Cref{tab:clip,fig:clipping}).

\subsection{High-Dimensional Strongly Convex Speedup}\label{sec:exp-hd}

\textbf{On a strictly strongly convex $d_y=102\,400$ convolutional bilevel task, FD-SPABA, FD-SFFBA,
and FD-SAGA deliver $1.52$--$1.59\times$ wall-clock speedup, $2.71$--$2.83\times$ lower training
memory, and $2.9$--$3.4\times$ lower final $\norm{\nabla H}^2$ within a $150$\,s budget.}

Evaluating a convolutional $\log\cosh$ task ($d_y=102\,400$, $d_x=64$, $N=128$, $\mu=0.05$) on an
NVIDIA L4 GPU at $\delta=10^{-2}$ and $R=100$ (\Cref{fig:hd,tab:conv_hd}) shows that dropping
second-order autodiff graphs cuts training memory nearly threefold and raises throughput over $50\%$,
allowing all three FD-X solvers to complete over twice as many passes and reach tighter stationarity
within equal wall-clock time.

\subsection{Deep Neural Network Scale: CIFAR-10 Data Hyper-Cleaning}\label{sec:exp-dnn}

\textbf{At 11.2M lower-level parameters, forward-difference surrogates cut training GPU memory by
$3.1\times$ and accelerate end-to-end convergence by $2.3\times$ over exact reverse-over-reverse HVP
with matching test accuracy and cleaning AUC.}

On CIFAR-10 data hyper-cleaning (40\% label corruption, 11.2M-parameter ResNet-18-GN, RTX 4090D),
exact reverse-over-reverse (rr) runs $2.4$--$3.2\times$ slower with $2.8$--$3.9\times$ higher memory
across batch sizes $64$--$512$, while forward-over-reverse uses $5.3$--$6.8\times$ more memory and
exhausts memory at batch 1024; activation checkpointing leaves rr memory unchanged because inner
gradient graphs remain retained. Over 20-minute training (\Cref{tab:cleaning}), memoryless FD-SOBA
at $\delta=0.01$ matches SOBA-rr in loss, accuracy, and AUC while running $2.27\times$ faster in
under a third of the memory. Paired SPABA-rr and FD-SPABA runs coincide until nonconvex weight drift
renders gradient tables stale, motivating FD-SOBA. Meanwhile, FD-SRMBA attains top AUC slowly under
decaying steps, F2SA stalls near chance AUC, and BOME memorizes corrupted validation labels without
improving test accuracy, with both penalty baselines using over twice FD-SOBA's memory.

\begin{table}[t]
\centering
\caption{CIFAR-10 hyper-cleaning (40\% corruption, 11.2M ResNet-18-GN, 5 seeds, mean $\pm$ std;
$t_{1.17}$: median time to validation loss $\le 1.17$; memory excludes $0.79$\,GB model base;
$^\dagger$validation-coupled lower-level update).}
\label{tab:cleaning}
\scriptsize
\setlength{\tabcolsep}{1.3pt}
\begin{tabular}{@{}lcccccc@{}}
\toprule
Method & Val.\ Loss & Acc. & AUC & $t_{1.17}$ & it/s & Mem.\\
\midrule
SOBA (rr) & $1.156{\pm}.026$ & $.558{\pm}.009$ & $.857{\pm}.013$ & 840s\,(3/5) & 3.94 & 5.86G\\
FD-SOBA & $1.171{\pm}.037$ & $.555{\pm}.017$ & $.851{\pm}.021$ & 360s\,(4/5) & 8.93 & 1.89G\\
FD-SRMBA & $1.442{\pm}.011$ & $.484{\pm}.005$ & $.876{\pm}.002$ & --- & 4.22 & 2.14G\\
F2SA & $1.590{\pm}.002$ & $.488{\pm}.005$ & $.485{\pm}.011$ & --- & 0.82 & 3.93G\\
BOME & $0.000{\pm}.000^\dagger$ & $.424{\pm}.002$ & $.553{\pm}.008$ & 180s\,(5/5)$^\dagger$ & 3.10 & 3.92G\\
\bottomrule
\end{tabular}
\end{table}

\section{Conclusion}\label{sec:conclusion}

Motivated by the memory and runtime cost of exact second-order products in single-loop bilevel
optimization, we resolved the step-size and condition-number bottlenecks of finite-difference
solvers via \emph{exact surrogate tracking} on $\cB_R$ and \emph{four-part Lyapunov decomposition}.
Treating difference quotients on $\cB_R$ as unbiased evaluations of a $\delta$-free smooth surrogate
eliminates $\delta$ from variance-reduction recursions and isolates truncation error to a clean
stationarity floor. Combining upper descent with the function-value and local-curvature potentials
$(\Phi_y,\Phi_z)$ and split $(u,z)$-staleness accounting then cancels all intermediate tracking
errors under telescoping sums.

Plugging standard stochastic estimators into this unified architecture yields the FD-SPABA,
FD-SFFBA, FD-SAGA, FD-SRMBA, and FD-SOBA suite, cutting condition-number scaling from $\kappa^{12}$
to $\kappa^4$ in finite sums and $\kappa^{18}$ to $\kappa^9$ in STORM, improving exact-HVP PnPBO
identically, and relaxing difference steps from $O(\epsilon^{1.5})$ to tight $\Theta(\sqrt\epsilon)$
and $\Theta(\epsilon^{1/4})$ regimes inside the \texttt{float32} stability window. Extending our
four-part $(\Phi_y,\Phi_z)$ potential to Polyak--\L{}ojasiewicz lower levels \citep{zhang26decpl}
and narrowing the gap between single-loop upper bounds and the $\kappa^{3/2}$ deterministic and
$\kappa^{5/2}$ stochastic first-order lower bounds \citep{ji26lb} remain open directions.

\clearpage
\section*{Impact Statement}
This work advances the theoretical foundations and memory efficiency of single-loop bilevel
optimization. Its empirical and analytical contributions are methodological, carrying no direct
negative societal risks while reducing the GPU energy and memory footprint of hyperparameter and
data-curation pipelines.

\clearpage
\onecolumn
\appendix
\crefalias{section}{appendix}
\crefalias{subsection}{appendix}
\section{Proofs of Surrogate Properties and Clipping Necessity}\label{app:surrogate}

We first prove \Cref{lem:bias,lem:lip,prop:clip,prop:instances} characterizing the finite-difference
surrogate on the clipping ball $\cB_R:=\{z\in\R^{d_y}:\norm z\le R\}$ with $R\ge C_f/\mu$. Recall
the stacked matrix $M_j(u):=\partial_y\nabla G_j(u)=[\nabla_{12}^2 G_j(u),\,\nabla_{22}^2 G_j(u)]^\top$.
Because $\nabla G_j$ is $L_1$-smooth in the mean-squared sense (\Cref{as:ms,as:exp}), we have
\begin{equation}\label{eq:Mbound}
\frac1m\sum_{j=1}^m\norm{M_j(u)z}^2\le L_1^2\norm z^2,
\qquad
\norm{M(u)z}\le L_1\norm z,
\end{equation}
and analogously $\E_\zeta\norm{M_\zeta(u)z}^2\le L_1^2\norm z^2$ in the expectation setting.

\subsection{Proof of \texorpdfstring{\Cref{lem:bias}}{Lemma 1}}
By the fundamental theorem of calculus, $\Psi^\delta(u,z)-\Phi(u,z)=\int_0^1[M(x,y+t\delta z)-M(x,y)]z\,dt$.
Under \Cref{as:g}, $\nabla^2 g$ is $L_2$-Lipschitz, so the integrand norm is bounded by
$L_2 t\delta\norm z^2$. Integrating over $t\in[0,1]$ yields
$\norm{\Psi^\delta(u,z)-\Phi(u,z)}\le\frac12 L_2\delta\norm z^2\le\frac12 L_2\delta R^2=:\bias_\delta$
for all $z\in\cB_R$. Since coordinate block projection $[\cdot]_x$ or $[\cdot]_y$ is nonexpansive,
$\norm{\Dt^x(u,z)-D^x(u,z)}\le\bias_\delta$ and $\norm{\Dt^z(u,z)-D^z(u,z)}\le\bias_\delta$. \qed

\subsection{Proof of \texorpdfstring{\Cref{lem:lip}}{Lemma 2}}
Fix $u=(x,y)$, $u'=(x',y')$, and $z,z'\in\cB_R$, and define $a_t:=(x,y+t\delta z)$ and
$b_t:=(x',y'+t\delta z')$ for $t\in[0,1]$. Using \eqref{eq:Psi}, decompose
$\Psi_j^\delta(u,z)-\Psi_j^\delta(u',z')=\mathrm{(I)}_j+\mathrm{(II)}_j$, where
\[
\mathrm{(I)}_j:=\int_0^1\big[M_j(a_t)-M_j(b_t)\big]z\,dt,
\qquad
\mathrm{(II)}_j:=\int_0^1 M_j(b_t)(z-z')\,dt.
\]
Notice $\norm{a_t-b_t}\le\norm{u-u'}+t\delta\norm{z-z'}$. Using Jensen's inequality in $t$,
$\norm z\le R$, and \Cref{as:ms},
\[
\frac1m\sum_{j=1}^m\norm{\mathrm{(I)}_j}^2
\le R^2\int_0^1\frac1m\sum_{j=1}^m\norm{M_j(a_t)-M_j(b_t)}^2 dt
\le 2L_2^2 R^2\Big(\norm{u-u'}^2+\frac{\delta^2}{3}\norm{z-z'}^2\Big).
\]
For the second term, \eqref{eq:Mbound} and Jensen's inequality give
$\frac1m\sum_{j=1}^m\norm{\mathrm{(II)}_j}^2\le L_1^2\norm{z-z'}^2$. Combining both via
$\norm{a+b}^2\le 2\norm a^2+2\norm b^2$ and imposing $0<\delta\le L_1/(L_2 R)$ yields
$\frac43 L_2^2 R^2\delta^2\le\frac43 L_1^2$, so the coefficient on $L_1^2\norm{z-z'}^2$ is at
most $2+\frac43<4$. The expectation case follows verbatim with $\E_\zeta$ replacing $\frac1m\sum_j$. \qed

\subsection{Proof of \texorpdfstring{\Cref{prop:clip}}{Proposition 1}}
Consider $g(x,y)=\frac{3\mu}{4}(y-x)^2+\psi(y)$ with $\psi''(y):=\frac{\mu}{2}\tanh\big(\frac{2L_2}{\mu}y\big)$
and $\psi(0)=\psi'(0)=0$. Since $|\tanh(\cdot)|\le 1$, $\mu\le g_{yy}(x,y)\le 2\mu$,
and $|\psi'''(y)|=L_2\,\mathrm{sech}^2\big(\frac{2L_2}{\mu}y\big)\le L_2$. At $u_0=(0,0)$ and
$z=\frac{\mu}{L_2\delta}$, differentiating $\Psi^\delta_y((0,y),z)=\frac{3\mu}{2}z+\frac{\psi'(y+\delta z)-\psi'(y)}{\delta}$
at $y=0$ yields
\[
\partial_y\Psi^\delta_y((0,0),z)
=\frac{\psi''(\delta z)-\psi''(0)}{\delta}
=\frac{\mu\tanh(2)}{2\delta}.
\]
Taking $u'=(0,h)$ with $h\to 0$ establishes the $\Omega(\mu/\delta)$ Lipschitz lower bound. \qed

\subsection{Proof of \texorpdfstring{\Cref{prop:instances}}{Proposition 2}}
For part (a), decomposing $\Phi_j(u,z)-\Phi_j(u',z')=(M_j(u)-M_j(u'))z+M_j(u')(z-z')$ and
applying $\norm{a+b}^2\le 2\norm a^2+2\norm b^2$ together with \eqref{eq:Mbound}, $\norm{z}\le R$,
and \Cref{as:ms,as:exp} yields (S2) with $(\Lambda_u,\Lambda_z)=(\sqrt2 L_2 R,\sqrt2 L_1)$, while
$\E_\zeta\norm{(M_\zeta(u)-M(u))z}^2\le\sigma_2^2 R^2$ gives $\sigma_\Psi=\sigma_2 R$. Part (b) follows
from \Cref{lem:bias,lem:lip} together with $\E_\zeta\norm{\Psi_\zeta^\delta-\Psi^\delta}^2\le
\int_0^1\E_\zeta\norm{(M_\zeta(x,y+t\delta z)-M(x,y+t\delta z))z}^2dt\le\sigma_2^2 R^2$. For
part (c), write $\Psi_j^{c,\delta}(u,z)=\frac12\int_{-1}^1 M_j(x,y+t\delta z)z\,dt$. Expanding
$M(x,y+t\delta z)z-M(x,y)z=t\delta\partial_y M(x,y)[z,z]+r(t)$, $L_3$-smoothness of $\nabla^3 g$
yields $\norm{r(t)}\le\frac{L_3}{2}t^2\delta^2\norm z^3$; the odd $t\delta$ term vanishes over
$[-1,1]$, leaving $\norm{\Psi^{c,\delta}(u,z)-\Phi(u,z)}\le\frac12\int_{-1}^1\frac{L_3}{2}t^2\delta^2\norm z^3 dt
=\frac{L_3}{6}\delta^2\norm z^3\le\frac16 L_3\delta^2 R^3$. Because $\int_{-1}^1 t^2\frac{dt}{2}=\frac13$
matches $\int_0^1 t^2 dt=\frac13$, the proof of \Cref{lem:lip} and $\sigma_\Psi=\sigma_2 R$
carry over with identical constants $(2L_2R,2L_1)$ for $0<\delta\le L_1/(L_2R)$.

For part (d), let $t_{\max}:=\max_s|t_s|$, $W:=\sum_s|w_s t_s|$, and $C_w:=\sum_s|w_s||t_s|^{p+1}$.
Defining $\varphi(t):=\nabla g(x,y+t\delta z)$, order-$p$ Taylor expansion with integral remainder
of $\partial_y^p\nabla g$ gives $\norm{\Psi^{\delta,(p)}(u,z)-\Phi(u,z)}\le\frac{C_w L_{p+1}}{(p+1)!}\delta^p R^{p+1}$
under the stencil moment conditions. Moreover, $\sum_s w_s=0$ rewrites
$\Psi_j^{\delta,(p)}(u,z)=\sum_s w_s t_s \Psi_j^{(t_s\delta)}(u,z)$ as a linear combination of
forward-difference surrogates. Whenever $\delta t_{\max}\le L_1/(L_2R)$, Cauchy--Schwarz with
weights $|w_s t_s|$ gives $(\Lambda_u,\Lambda_z)=(2W L_2 R, 2W L_1)$ and $\sigma_\Psi\le W\sigma_2 R$.
For part (e), $1$-Lipschitzness of $T_\theta$ combined with part (a) gives (S2) with
$(\sqrt2 L_2 R,\sqrt2 L_1)$, and minimizing
second moments around the mean yields $\E\norm{T_\theta(\Phi_\zeta)-\E T_\theta(\Phi_\zeta)}^2\le
\E\norm{T_\theta(\Phi_\zeta)-T_\theta(\Phi)}^2\le\E\norm{\Phi_\zeta-\Phi}^2\le\sigma_2^2 R^2$. \qed

\section{Four-Part Lyapunov Blocks: Outer Descent and \texorpdfstring{$(\Phi_y,\Phi_z)$}{(Phi\_y, Phi\_z)} Tracking}\label{app:lyap}

To establish the stationarity guarantees of \Cref{thm:transfer,thm:storm}, we organize the proof
around the four-part Lyapunov architecture in \eqref{eq:lyap-overview},
\[
\cL_k=\underbrace{\E H(x_k)}_{\text{Block 1 (\Cref{lem:reg})}}
+C_y\underbrace{\E\Phi_y(x_k,y_k)}_{\text{Block 2 (\Cref{lem:phiy})}}
+C_z\underbrace{\E\Phi_z(x_k,z_k)}_{\text{Block 3 (\Cref{lem:phiz})}}
+\underbrace{\mathcal R_k}_{\text{Block 4 (\Cref{lem:vr} or STORM)}}.
\]
Blocks 1--3 below depend only on the surrogate-tracking update rule in \Cref{alg:fd} and are shared
verbatim between \Cref{thm:transfer} and \Cref{thm:storm}: Block 1 bounds one-step upper objective
descent while isolating surrogate truncation bias $\bias^2$; Block 2 provides negative contraction
in $Y_k=\E\norm{y_k-y^*_k}^2$ and $\E\Delta_y^2$; and Block 3 provides negative contraction in
$Z_k=\E\norm{z_k-z^*_k}^2$ and $\E\Delta_z^2$ with $\Theta(\kappa^6)$ $x$-drift. Block 4 in
\Cref{app:transfer,app:storm} then cancels the estimator variances $s^E_k=\E\norm{v^E_k-\Dt^E_k}^2$.

Recall $y^*_k:=y^*(x_k)$, $z^*_k:=z^*(x_k)$, $H^*(x):=\nabla_{22}^2 g(x,y^*(x))$,
$L_{y^*}:=L_1/\mu$, $L_{z^*}:=(\frac{L_f}{\mu}+\frac{C_f L_2}{\mu^2})(1+L_{y^*})$,
$L_H:=(L_f+\frac{C_f L_2}{\mu})(1+L_{y^*})^2$, $L_{H^*}:=L_2(1+L_{y^*})$,
$M_{z^*}:=(L_f+L_2 R)(1+L_{y^*})$, $c_1:=L_f^2+L_2^2 R^2$, and $c_2:=L_1^2$.

\begin{lemma}[Block 1: Foundational regularity and upper-level descent]\label{lem:reg}
Under \Cref{as:f,as:g} and $R\ge C_f/\mu$:
\textup{(i)} $y^*$ is $L_{y^*}$-Lipschitz, $z^*$ is $L_{z^*}$-Lipschitz with $\norm{z^*(x)}\le C_f/\mu\le R$,
and $H^*$ is $L_{H^*}$-Lipschitz with $\mu I\preceq H^*(x)\preceq L_1 I$;
\textup{(ii)} $\nabla H$ is $L_H$-Lipschitz;
\textup{(iii)} if $\alpha\le\frac{1}{2L_H}$, then along $x_{k+1}=x_k-\alpha v^x_k$ under \textup{(S1)}
with bias $\bias$, writing $Y_k:=\E\norm{y_k-y^*_k}^2$, $Z_k:=\E\norm{z_k-z^*_k}^2$, and
$\Delta_x:=\norm{x_{k+1}-x_k}$,
\begin{equation}\label{eq:descent}
\E H(x_{k+1})-\E H(x_k)\le-\frac{\alpha}{2}\E\norm{\nabla H(x_k)}^2-\frac{1}{4\alpha}\E\Delta_x^2
+\alpha s^x_k+4c_1\alpha Y_k+4c_2\alpha Z_k+4\alpha\bias^2.
\end{equation}
\end{lemma}

\begin{proof}
Implicit differentiation yields $\nabla y^*(x)=-\nabla_{21}^2 g(x,y^*(x))H^*(x)^{-1}$ and
$H^*(x)z^*(x)=\nabla_2 f(x,y^*(x))$, from which the Lipschitz moduli in (i)--(ii) follow directly
as in \citet[Lemma~4]{pnpbo}. For (iii), $L_H$-smoothness of $H$ and
$-\alpha\langle\nabla H(x_k),v^x_k\rangle=-\frac{\alpha}{2}\norm{\nabla H(x_k)}^2-\frac{1}{2\alpha}\Delta_x^2
+\frac{\alpha}{2}\norm{v^x_k-\nabla H(x_k)}^2$ give, for $\alpha\le\frac{1}{2L_H}$,
$H(x_{k+1})-H(x_k)\le-\frac{\alpha}{2}\norm{\nabla H(x_k)}^2-\frac{1}{4\alpha}\Delta_x^2
+\frac{\alpha}{2}\norm{v^x_k-\nabla H(x_k)}^2$. Now decompose
\[
\begin{aligned}
v^x_k-\nabla H(x_k)
&=\big(v^x_k-\Dt^x_k\big)+\big(\Dt^x_k-D^x_k\big)
+\big(\nabla_1 f(x_k,y_k)-\nabla_1 f(x_k,y^*_k)\big)\\
&\quad-\big(M_x(x_k,y_k)-M_x(x_k,y^*_k)\big)z_k-M_x(x_k,y^*_k)(z_k-z^*_k).
\end{aligned}
\]
Applying Cauchy--Schwarz with weights $(\frac{1}{2},\frac{1}{8},\frac{1}{8},\frac{1}{8},\frac{1}{8})$,
whose sum is $1$, yields
$\norm{v^x_k-\nabla H(x_k)}^2\le 2\norm{v^x_k-\Dt^x_k}^2+8\big(\bias^2+L_f^2\norm{y_k-y^*_k}^2
+L_2^2 R^2\norm{y_k-y^*_k}^2+L_1^2\norm{z_k-z^*_k}^2\big)$. Multiplying by $\frac{\alpha}{2}$ and
taking expectations gives \eqref{eq:descent}.
\end{proof}

\begin{lemma}[Block 2: Lower-level function-value tracking]\label{lem:phiy}
Under \Cref{as:f,as:g}, if $\beta\le\frac{1}{2L_1}$, then along $y_{k+1}=y_k-\beta v^y_k$,
\begin{equation}\label{eq:phiy}
\E\Phi_y(x_{k+1},y_{k+1})-\E\Phi_y(x_k,y_k)
\le-\frac{3\mu^2\beta}{8}Y_k-\frac{1}{8\beta}\E\Delta_y^2+\frac{\beta}{2}s^y_k+D_{yx}(\beta)\E\Delta_x^2,
\end{equation}
where $D_{yx}(\beta):=\frac{2L_1^2}{\mu^2\beta}+2L_1^2\beta+\frac{L_1 L_{y^*}}{2}$.
\end{lemma}

\begin{proof}
By $L_1$-smoothness of $g(x_k,\cdot)$, $-\beta\langle D^y_k,v^y_k\rangle=-\frac{\beta}{2}\norm{D^y_k}^2
-\frac{1}{2\beta}\Delta_y^2+\frac{\beta}{2}\norm{v^y_k-D^y_k}^2$, $\frac{1}{2\beta}-\frac{L_1}{2}\ge\frac{1}{4\beta}$,
and $\norm{D^y_k}\ge\mu\norm{y_k-y^*_k}$, we obtain
$\Phi_y(x_k,y_{k+1})-\Phi_y(x_k,y_k)\le-\frac{\mu^2\beta}{2}\norm{y_k-y^*_k}^2-\frac{1}{4\beta}\Delta_y^2+\frac{\beta}{2}\norm{v^y_k-D^y_k}^2$.
For the $x$-drift, let $x(t):=x_k+t(x_{k+1}-x_k)$. By Danskin's theorem ($\nabla_2 g(x,y^*(x))=0$),
$\nabla_x[g(x,y^*(x))]=\nabla_1 g(x,y^*(x))$, so $L_1$-smoothness gives
\begin{align*}
\Phi_y(x_{k+1},y_{k+1})-\Phi_y(x_k,y_{k+1})
&=\int_0^1\big\langle\nabla_1 g(x(t),y_{k+1})-\nabla_1 g(x(t),y^*(x(t))),\,x_{k+1}-x_k\big\rangle\,dt\\
&\le L_1\norm{y_k-y^*_k}\Delta_x+L_1\Delta_y\Delta_x+\frac{L_1 L_{y^*}}{2}\Delta_x^2.
\end{align*}
Applying Young's inequality twice, $L_1\norm{y_k-y^*_k}\Delta_x\le\frac{\mu^2\beta}{8}\norm{y_k-y^*_k}^2+\frac{2L_1^2}{\mu^2\beta}\Delta_x^2$
and $L_1\Delta_y\Delta_x\le\frac{1}{8\beta}\Delta_y^2+2L_1^2\beta\Delta_x^2$, summing both pieces,
and taking expectations completes the proof.
\end{proof}

\begin{lemma}[Block 3: Projected quadratic auxiliary tracking]\label{lem:phiz}
Under \Cref{as:f,as:g}, fix $R\ge C_f/\mu$ and assume \textup{(S1)} with bias $\bias$. If
$\gamma\le\frac{1}{2L_1}$, then along $z_{k+1}=\Pi_{\cB_R}(z_k-\gamma v^z_k)$,
\begin{equation}\label{eq:phiz}
\E\Phi_z(x_{k+1},z_{k+1})-\E\Phi_z(x_k,z_k)
\le-\frac{\mu^2\gamma}{16}Z_k-\frac{3}{16\gamma}\E\Delta_z^2+\frac{9\gamma}{2}s^z_k
+\frac{9\gamma}{2}\bias^2+9c_1\gamma Y_k+D_{zx}(\gamma)\E\Delta_x^2,
\end{equation}
where $D_{zx}(\gamma):=\frac{8(L_{H^*}R+M_{z^*})^2}{\mu^2\gamma}+\frac{1}{2}L_{z^*}M_{z^*}$.
\end{lemma}

\begin{proof}
Set $H^*_k:=H^*(x_k)$, $e_k:=v^z_k-\nabla_z\Phi_z(x_k,z_k)$, noting
$\nabla_z\Phi_z(x_k,z_k)=H^*_k(z_k-z^*_k)=D^z(x_k,y^*_k,z_k)$. Strong convexity of
$w\mapsto\langle v^z_k,w-z_k\rangle+\frac{1}{2\gamma}\norm{w-z_k}^2$ implies for all $w\in\cB_R$:
$\langle v^z_k,z_{k+1}-z_k\rangle+\frac{1}{2\gamma}\Delta_z^2+\frac{1}{2\gamma}\norm{w-z_{k+1}}^2
\le\langle v^z_k,w-z_k\rangle+\frac{1}{2\gamma}\norm{w-z_k}^2$.
Evaluating at (a) $w=z_k\in\cB_R$ gives $\langle v^z_k,z_{k+1}-z_k\rangle+\frac{1}{\gamma}\Delta_z^2\le 0$.
Evaluating at (b) $w=(1-\tau)z_k+\tau z^*_k\in\cB_R$ with $\tau:=\mu\gamma\in(0,\frac12]$ and
dropping $\frac{1}{2\gamma}\norm{w-z_{k+1}}^2\ge 0$ yields
\[
\langle v^z_k,z_{k+1}-z_k\rangle+\frac{1}{2\gamma}\Delta_z^2
\le -2\tau\Phi_z(x_k,z_k)+\mu\gamma\langle e_k,z^*_k-z_k\rangle+\frac{\mu^2\gamma}{2}\norm{z_k-z^*_k}^2
\le -\frac{\mu\gamma}{2}\Phi_z(x_k,z_k)+\gamma\norm{e_k}^2,
\]
using $-2\tau\Phi_z\le-\tau\Phi_z-\frac{\mu\tau}{2}\norm{z_k-z^*_k}^2$ and Young's inequality
$\mu\gamma\langle e_k,z^*_k-z_k\rangle\le\frac{\mu\gamma}{2}\Phi_z+\gamma\norm{e_k}^2$.
Averaging (a) and (b) gives $\langle v^z_k,z_{k+1}-z_k\rangle+\frac{3}{4\gamma}\Delta_z^2
\le-\frac{\mu\gamma}{4}\Phi_z(x_k,z_k)+\frac{\gamma}{2}\norm{e_k}^2$. Combining with
$L_1$-smoothness of $\Phi_z(x_k,\cdot)$, $\frac{L_1}{2}\le\frac{1}{4\gamma}$, and
$-\langle e_k,z_{k+1}-z_k\rangle\le\frac{1}{4\gamma}\Delta_z^2+\gamma\norm{e_k}^2$ yields
$\Phi_z(x_k,z_{k+1})-\Phi_z(x_k,z_k)\le-\frac{\mu\gamma}{4}\Phi_z(x_k,z_k)-\frac{1}{4\gamma}\Delta_z^2+\frac{3\gamma}{2}\norm{e_k}^2$.
Expanding $\norm{e_k}^2\le 3\norm{v^z_k-\Dt^z_k}^2+3\bias^2+6c_1\norm{y_k-y^*_k}^2$ bounds
$\frac{3\gamma}{2}\norm{e_k}^2$.

For the $x$-drift, let $d_k:=z_{k+1}-z^*_k$ ($\norm{d_k}\le 2R$) and $\delta_{z^*}:=z^*_k-z^*_{k+1}$.
Then
$\Phi_z(x_{k+1},z_{k+1})-\Phi_z(x_k,z_{k+1})=\frac12 d_k^\top(H^*_{k+1}-H^*_k)d_k
+d_k^\top H^*_{k+1}\delta_{z^*}+\frac12\delta_{z^*}^\top H^*_{k+1}\delta_{z^*}$.
Subtracting $H^*_{k+1}z^*_{k+1}=\nabla_2 f(x_{k+1},y^*_{k+1})$ from $H^*_k z^*_k=\nabla_2 f(x_k,y^*_k)$
yields the cancellation identity
$H^*_{k+1}\delta_{z^*}=(H^*_{k+1}-H^*_k)z^*_k+\nabla_2 f(x_k,y^*_k)-\nabla_2 f(x_{k+1},y^*_{k+1})$,
whence $\norm{H^*_{k+1}\delta_{z^*}}\le (L_{H^*}R+L_f(1+L_{y^*}))\Delta_x=M_{z^*}\Delta_x$.
Thus the first two terms are bounded by
$(L_{H^*}R+M_{z^*})\Delta_x\norm{d_k}\le\frac{\mu^2\gamma}{32}\norm{d_k}^2
+\frac{8(L_{H^*}R+M_{z^*})^2}{\mu^2\gamma}\Delta_x^2$, while the third is at most
$\frac12 L_{z^*}M_{z^*}\Delta_x^2$. Using $\norm{d_k}^2\le 2\norm{z_k-z^*_k}^2+2\Delta_z^2$,
$-\frac{\mu\gamma}{4}\Phi_z(x_k,z_k)\le-\frac{\mu^2\gamma}{8}\norm{z_k-z^*_k}^2$, and
$\frac{\mu^2\gamma}{16}\le\frac{1}{16\gamma}$ completes the proof.
\end{proof}

\section{Block 4 Estimator Residual, Term Cancellation, and FD-X Complexities}\label{app:transfer}

We now instantiate Block 4 of the Lyapunov function,
$\mathcal R_k=\sum_{E\in\{x,y,z\}}(A_E s^E_k+A'_{E,u}\varrho^{E,u}_k+A'_{E,z}\varrho^{E,z}_k)$,
verify \Cref{def:interface} for PAGE, ZeroSARAH, SAGA, and Minibatch, and execute the term-by-term
cancellation that proves \Cref{thm:transfer} and \Cref{cor:kappa}.

Set $\tilde c_1:=2(L_f^2+\Lambda_u^2)$ and $\tilde c_2:=2\Lambda_z^2$. Under \Cref{def:surrogate}
and $\norm{a+b}^2\le 2\norm a^2+2\norm b^2$, for $E\in\{x,z\}$ every component or population
pair satisfies $\E\norm{\Dt^E_{I,J}(u,z)-\Dt^E_{I,J}(u',z')}^2\le\tilde c_1\norm{u-u'}^2+\tilde c_2\norm{z-z'}^2$,
and $\E\norm{\Dt^y_J(u)-\Dt^y_J(u')}^2\le L_1^2\norm{u-u'}^2$, with variance bounds
$\sigma_x^2=\sigma_z^2:=2\sigma_f^2+2\sigma_\Psi^2$ and $\sigma_y^2:=\sigma_1^2$.

\begin{lemma}[Block 4: Interface verification for PAGE, ZeroSARAH, SAGA, and Minibatch]\label{lem:vr}
Under \Cref{as:f,as:g,as:ms,as:exp} and a surrogate-exact oracle \textup{(S1)--(S3)}:
\textup{(a)} PAGE with $b\ge\sqrt N$, $p=b/(N+b)$ (finite sum) or refresh batch $\tau'$,
$b\ge\sqrt{\tau'}$, $p=b/(\tau'+b)$ (expectation) satisfies \Cref{def:interface} with
$A_E=w_E/p$, $A'_{E,r}=0$, $(\Omega_1,\Omega_2,\Omega_B)=(\tilde c_1,\tilde c_2,L_1^2)$, and
$\Delta_E=0$ (finite sum) or $\Delta_E=p\sigma_E^2/\tau'$ (expectation);
\textup{(b)} ZeroSARAH with $b\in[\lceil\sqrt N\rceil,N]$, $\bar\rho=b/(2N)$, and full
init satisfies \Cref{def:interface} with $A_E=w_E/\bar\rho$, $\Delta_E=0$, and
$(\Omega_1,\Omega_2,\Omega_B)=44(\tilde c_1,\tilde c_2,L_1^2)$;
\textup{(c)} FD-SAGA with $b\in[\lceil N^{2/3}\rceil,N]$ and full init satisfies
\Cref{def:interface} with $A_E=w_E$, $\Delta_E=0$, and
$(\Omega_1,\Omega_2,\Omega_B)=50(\tilde c_1,\tilde c_2,L_1^2)$;
\textup{(d)} Minibatch ($v^E_k=\Dt^E_{k;I_k,J_k}$) satisfies \Cref{def:interface} with
$\phi_E=0$, $A_E=w_E$, $A'_{E,r}=0$, $(\Omega_1,\Omega_2,\Omega_B)=(0,0,0)$, and $\Delta_E=\sigma_E^2/b$.
\end{lemma}

\begin{proof}
Part (d) is immediate from conditional unbiasedness: $s^E_{k+1}\le\sigma_E^2/b$. For (a), PAGE
gives $s^E_{k+1}\le(1-p)s^E_k+\frac{1-p}{b}Q^E_k+\Delta_E$; setting $A_E=w_E/p$ yields
$(1-p)/(pb)\le 1$ when $b^2\ge N$ (or $b^2\ge\tau'$).
For (b) and (c), set $\varrho^{x,u}_k=\varrho^{z,u}_k:=\frac1n\sum_i\E\norm{u_k-w_{k,i}}^2
+\frac1m\sum_j\E\norm{u_k-\tilde w_{k,j}^u}^2$, $\varrho^{y,u}_k:=\frac1m\sum_j\E\norm{u_k-\tilde w_{k,j}^u}^2$,
$\varrho^{x,z}_k=\varrho^{z,z}_k:=\frac1m\sum_j\E\norm{z_k-\tilde w_{k,j}^z}^2$, and
$\varrho^{y,z}_k\equiv 0$ (with $\tau_{y,z}=\hat\pi_{y,z}=A'_{y,z}=0$). For any $1\le b\le N$ and
$n\ge 1$, the unsampled probability $1-q_n:=(1-1/n)^b$ satisfies $1-q_n\le 1-\frac{b}{2N}$:
if $b\le n$, $(1-1/n)^b\le e^{-b/n}\le 1-(1-e^{-1})\frac{b}{n}\le 1-\frac{b}{2n}\le 1-\frac{b}{2N}$;
if $b>n$, $(1-1/n)^b\le (1-1/n)^n\le e^{-1}<\frac12\le 1-\frac{b}{2N}$; and identically
$1-q_m\le 1-\frac{b}{2N}$. Writing $w_{k+1,i}=u_k$ if $i\in I_k$ and $w_{k,i}$ otherwise,
Young's inequality applied pointwise before taking expectations with parameter $\frac{b}{4N}$ gives
\[
\norm{u_{k+1}-w_{k+1,i}}^2
\le\Big(1+\frac{b}{4N}\Big)\mathbf{1}\{i\notin I_k\}\norm{u_k-w_{k,i}}^2
+\Big(1+\frac{4N}{b}\Big)\Delta_u^2.
\]
Conditioning on $\cF_k$ (so $u_k,w_{k,i}$ are $\cF_k$-measurable and
$\mathbb{P}(i\notin I_k\mid\cF_k)=1-q_n\le 1-\frac{b}{2N}$), using
$(1-\frac{b}{2N})(1+\frac{b}{4N})\le 1-\frac{b}{4N}$ and $1+\frac{4N}{b}\le\frac{5N}{b}$ for $b\le N$,
and taking total expectation yields $\E\norm{u_{k+1}-w_{k+1,i}}^2\le(1-\frac{b}{4N})\E\norm{u_k-w_{k,i}}^2
+\frac{5N}{b}\E\Delta_u^2$, and analogously for $\tilde w^u_{k+1,j}$ and $\tilde w^z_{k+1,j}$.
Averaging and summing over $i,j$ gives $\varrho^{E,u}_{k+1}\le(1-\frac{b}{4N})\varrho^{E,u}_k+\frac{10N}{b}\E\Delta_u^2$
for $E\in\{x,z\}$ (with $\frac{5N}{b}\le\frac{10N}{b}$ for $\varrho^{E,z}$ and $\varrho^{y,u}$), i.e.\
$\lambda_E=1-\frac{b}{4N}$ and $\hat\pi_{E,u}=\hat\pi_{E,z}=\frac{10N}{b}$ (with $\hat\pi_{y,z}=0$).

In (b), denoting by $S^E_k$ the stored table mean at $(w_{k,i},\tilde w_{k,j}^u,\tilde w_{k,j}^z)$
and by $\widehat{\Dt}^E_{k;I_k,J_k}$ its minibatch counterpart, ZeroSARAH updates
$v^E_{k+1}=(1-\bar\rho)v^E_k+(\Dt^E_{k+1;I_k,J_k}-\Dt^E_{k;I_k,J_k})
+\bar\rho(\Dt^E_{k;I_k,J_k}-\widehat{\Dt}^E_{k;I_k,J_k}+S^E_k)$, so
$v^E_{k+1}-\Dt^E_{k+1}=(1-\bar\rho)(v^E_k-\Dt^E_k)+\mathcal Z_k+\bar\rho\omega_k$,
with zero-mean residuals
$\mathcal Z_k:=(\Dt^E_{k+1;I_k,J_k}-\Dt^E_{k;I_k,J_k})-(\Dt^E_{k+1}-\Dt^E_k)$ and
$\omega_k:=(\Dt^E_{k;I_k,J_k}-\widehat{\Dt}^E_{k;I_k,J_k})-(\Dt^E_k-S^E_k)$.
Componentwise (S2$'$) bounds $\E\norm{\mathcal Z_k}^2\le Q^E_k/b$ and
$\E\norm{\omega_k}^2\le(\tilde c_1\varrho^{E,u}_k+\tilde c_2\varrho^{E,z}_k)/b$ for $E\in\{x,z\}$
(and $L_1^2\varrho^{y,u}_k/b$ for $E=y$). Choosing $A_E=w_E/\bar\rho$,
$A'_{E,u}=4w_E\tilde c_1/b$, $A'_{E,z}=4w_E\tilde c_2/b$ (and $A'_{y,u}=4w_y L_1^2/b$,
$A'_{y,z}=0$) checks \Cref{def:interface} with $A_E\tau_{E,r}-A'_{E,r}\frac{b}{4N}=0$ and
$(A_E\pi_E\tilde c+A'_{E,r}\hat\pi_{E,r})/w_E=\frac{4N}{b^2}\tilde c+\frac{40N}{b^2}\tilde c
\le 44\tilde c$ for $b\ge\sqrt N$.
In (c), $s^E_{k+1}\le(\tilde c_1\varrho^{E,u}_{k+1}+\tilde c_2\varrho^{E,z}_{k+1})/b$ for
$E\in\{x,z\}$ (and $L_1^2\varrho^{y,u}_{k+1}/b$ for $E=y$). Substituting the staleness
recursion above (dropping $-\frac{b}{4N}\le 0$ inside $s^E_{k+1}$) gives $\phi_E=0$, $\pi_E=10N/b^2$,
$\tau_{E,u}=\tilde c_1/b$, $\tau_{E,z}=\tilde c_2/b$. Setting $A_E=w_E$,
$A'_{E,u}=4Nw_E\tilde c_1/b^2$, $A'_{E,z}=4Nw_E\tilde c_2/b^2$ (and $A'_{y,u}=4Nw_y L_1^2/b^2$,
$A'_{y,z}=0$) gives $(A_E\pi_E\tilde c_r+A'_{E,r}\hat\pi_{E,r})/w_E=(\frac{10N}{b^2}+\frac{40N^2}{b^3})\tilde c_r\le 50\tilde c_r$
(and analogously $50L_1^2$ for $E=y$) when $b\ge N^{2/3}$.
\end{proof}

\subsection{Proof of \texorpdfstring{\Cref{thm:transfer}}{Theorem 1}: Term-by-Term Lyapunov Cancellation}
For Block 4, subtracting $s^E_k$ and $\varrho^{E,r}_k$ from the two recursions in \Cref{def:interface},
multiplying by $A_E$ and $A'_{E,r}$, and summing over $E\in\{x,y,z\}$ with $w_x=\alpha$,
$w_y=\frac{C_y\beta}{2}$, $w_z=\frac{9C_z\gamma}{2}$, and $\varrho^{y,z}_k=\hat\pi_{y,z}=A'_{y,z}=0$ gives
\[
\mathcal R_{k+1}-\mathcal R_k
\le\sum_E\underbrace{A_E(\phi_E-1)}_{\le\,-w_E}s^E_k
+\sum_{E,r}\underbrace{\big(A_E\tau_{E,r}+A'_{E,r}(\lambda_E-1)\big)}_{\le\,0}\varrho^{E,r}_k
+\Upsilon_u\E\Delta_u^2+\Upsilon_z\E\Delta_z^2+\bar\Delta.
\]
Adding Block 1 \eqref{eq:descent}, $C_y$ times Block 2 \eqref{eq:phiy}, $C_z$ times Block 3
\eqref{eq:phiz}, and Block 4 above, and expanding $\Delta_u^2=\Delta_x^2+\Delta_y^2$, every
intermediate error term is nonpositive under our assumptions:
\begin{enumerate}[label=(\roman*),leftmargin=1.8em,itemsep=1.5pt]
\item \emph{Estimator variances $s^x_k,s^y_k,s^z_k$:} $+w_E s^E_k$ from Blocks 1--3 cancels against
$-w_E s^E_k$ from Block 4;
\item \emph{Table staleness $\varrho^{E,u}_k,\varrho^{E,z}_k$:} nonpositive by
$A_E\tau_{E,r}+A'_{E,r}(\lambda_E-1)\le 0$;
\item \emph{Lower-level error $Y_k$:} coefficient $4c_1\alpha+9c_1 C_z\gamma-\frac38 C_y\mu^2\beta\le 0$
by condition 1;
\item \emph{Auxiliary error $Z_k$:} coefficient $4c_2\alpha-\frac{1}{16}C_z\mu^2\gamma\le 0$ by
condition 2;
\item \emph{Upper displacement $\E\Delta_x^2$:} coefficient
$C_y D_{yx}(\beta)+C_z D_{zx}(\gamma)+\Upsilon_u-\frac{1}{4\alpha}\le 0$ by condition 3;
\item \emph{Lower displacement $\E\Delta_y^2$:} coefficient $\Upsilon_u-\frac{C_y}{8\beta}\le 0$ by
condition 4;
\item \emph{Auxiliary displacement $\E\Delta_z^2$:} coefficient
$\Upsilon_z-\frac{3C_z}{16\gamma}\le 0$ by condition 5.
\end{enumerate}
Dropping all seven nonpositive terms leaves the clean one-step Lyapunov inequality
\[
\cL_{k+1}-\cL_k\le-\frac{\alpha}{2}\E\norm{\nabla H(x_k)}^2+\Big(4\alpha+\frac{9}{2}C_z\gamma\Big)\bias^2+\bar\Delta.
\]
Telescoping over $k=0,\dots,K-1$, using $\cL_K\ge\E H(x_K)\ge H^*$, and dividing by $K\alpha/2$
completes the proof. \qed

\subsection{Closed-Form \texorpdfstring{$O(\kappa^4)$}{O(kappa4)} Step Sizes and Proof of \texorpdfstring{\Cref{cor:kappa}}{Corollary 1}}
Under the interface constants $(\Omega_1,\Omega_2,\Omega_B)$ of \Cref{lem:vr}, define
\begin{gather*}
\beta:=\min\Big\{\frac{1}{2L_1},\,\frac{1}{\sqrt{12\Omega_B}}\Big\},\qquad
\gamma:=\min\Big\{\frac{1}{2L_1},\,\frac{1}{\sqrt{48\Omega_2}}\Big\},\\
\alpha_z:=\sqrt{\frac{\mu^2\gamma}{1024\,c_2 D_{zx}(\gamma)}},\qquad
C_z:=\frac{64\,c_2\alpha_z}{\mu^2\gamma},\qquad
C_y:=\max\Big\{\frac{48\,c_1 C_z\gamma}{\mu^2\beta},\,108\,C_z\gamma\Omega_1\beta\Big\},
\end{gather*}
and set $\alpha$ to the minimum of
$\frac{1}{2L_H},\,\alpha_z,\,\frac{3C_y\mu^2\beta}{64c_1},\,\frac{1}{16C_y D_{yx}(\beta)},\,
\frac{1}{\sqrt{24\Omega_1}},\,\frac{1}{12C_y\beta\Omega_B},\,\frac{1}{108C_z\gamma\Omega_1},\,
\frac{C_y}{24\beta\Omega_1},\,\frac{3C_z}{32\gamma\Omega_2}$ (omitting zero-denominator entries
when $\Omega=0$). Term-by-term verification satisfies every condition of \Cref{thm:transfer}:
$4c_2\alpha\le 4c_2\alpha_z=\frac{1}{16}C_z\mu^2\gamma$; $4c_1\alpha+9c_1 C_z\gamma\le\frac{3}{16}C_y\mu^2\beta
+\frac{3}{16}C_y\mu^2\beta$; $\alpha\Omega_2+\frac{9}{2}C_z\gamma\Omega_2\le\frac{3C_z}{32\gamma}+\frac{3C_z}{32\gamma}$;
$\Upsilon_u\le 3\cdot\frac{C_y}{24\beta}=\frac{C_y}{8\beta}$; and
$C_y D_{yx}(\beta)+C_z D_{zx}(\gamma)+\Upsilon_u\le\big(\frac{1}{16}+\frac{1}{16}+\frac{3}{24}\big)\frac{1}{\alpha}=\frac{1}{4\alpha}$.

Under $L_f=L_1=L_2=C_f=1$, $\mu=1/\kappa$, $R=\kappa$: $\beta,\gamma=\Theta(1)$,
$D_{yx}(\beta)=\Theta(\kappa^2)$, $D_{zx}(\gamma)=\Theta(\kappa^6)$, $\alpha_z=\Theta(\kappa^{-4})$,
$C_z=\Theta(\kappa^{-2})$, $C_y=\Theta(\kappa^2)$, $\alpha=\Theta(\kappa^{-4})$, and
$C_\bias=8+9C_z\gamma/\alpha=\Theta(\kappa^2)$. Because $z_0\in\cB_R$ gives
$C_z\Phi_z(x_0,z_0)\le C_z\frac{L_1}{2}(2R)^2=O(1)$, we have
$(\cL_0-H^*)/\alpha=O(\kappa^4(\Delta_H+1+\kappa^2\Phi_y(x_0,y_0)))$. Setting $s^E_0=\varrho^{E,r}_0=0$
via one full initialization pass gives the finite-sum complexities with $\kappa^4$ under an
$\epsilon$-free $O((m+\sqrt m\kappa)\log\kappa)$ lower-level warm-start $\Phi_y(x_0,y_0)\le\kappa^{-2}$
at $x_0$, and $\kappa^6$ for cold $y_0$. For expectation methods,
$\bar\Delta/\alpha=O(\kappa^6\bar\sigma^2/\tau')$ for Gen.\ FD-SPABA (from $C_y\beta/\alpha\asymp\kappa^6$),
so $\tau'=\Theta(\kappa^6/\epsilon)$ and $b=\lceil\sqrt{\tau'}\rceil$ yield $O(\kappa^7\epsilon^{-1.5})$
(warm $y_0$) or $O(\kappa^9\epsilon^{-1.5})$ (cold $y_0$), while Minibatch FD-SOBA with
$b=\Theta(\kappa^6/\epsilon)$ yields $O(\kappa^{10}\epsilon^{-2})$ (warm $y_0$) or
$O(\kappa^{12}\epsilon^{-2})$ (cold $y_0$). Choosing $\delta$ so $C_\bias\bias^2\le\epsilon/2$ gives
$\delta=\Theta(\sqrt\epsilon\kappa^{-3})$ for $p=1$ and $\delta=\Theta(\epsilon^{1/4}\kappa^{-2})$
for $p=2$ when $L_3=O(1)$, since \Cref{prop:instances}(c) gives $C_\bias(\bias^c_\delta)^2=O(\kappa^8\delta^4)$. For exact-HVP PnPBO ($\bias=0$), every bound holds
verbatim. \qed

\section{Proof of Sharpened FD-SRMBA / FdeHBO Convergence \texorpdfstring{(\Cref{thm:storm})}{}}\label{app:storm}

Recall FD-SRMBA updates $\alpha_k=a(w+k)^{-1/3}$, $\beta_k=c_\beta\alpha_k$,
$\gamma_k=c_\gamma\alpha_k$, $\rho_k=c_\rho\alpha_k^2$, with single-sample update
$v^E_{k+1}=\Dt^E_{\xi_{k+1},\zeta_{k+1}}(u_{k+1},z_{k+1})+(1-\rho_{k+1})(v^E_k-\Dt^E_{\xi_{k+1},\zeta_{k+1}}(u_k,z_k))$.
Standard conditional expansion of recursive momentum with surrogate-exact (S2)--(S3) gives
\begin{equation}\label{eq:storm-rec}
s^E_{k+1}\le(1-\rho_{k+1})s^E_k+2\hat c_1\E\Delta_u^2+2\hat c_2\E\Delta_z^2+2\rho_{k+1}^2\sigma_x^2
\quad(E\in\{x,z\}),
\end{equation}
and $s^y_{k+1}\le(1-\rho_{k+1})s^y_k+2L_1^2\E\Delta_u^2+2\rho_{k+1}^2\sigma_1^2$, where
$\hat c_1:=2\tilde c_1$, $\hat c_2:=2\tilde c_2$, and $\sigma_x^2:=2\sigma_f^2+2\sigma_\Psi^2$.

Define $\overline D_{yx}:=\frac{2L_1^2}{\mu^2}+\frac12+\frac{2+L_{y^*}}{4}$,
$\overline D_{zx}:=\frac{8(L_{H^*}R+M_{z^*})^2}{\mu^2}+\frac{L_{z^*}M_{z^*}}{4L_1}$, and choose
time-invariant parameters
\begin{gather*}
c_\gamma:=\sqrt{\frac{1024\,c_2\overline D_{zx}}{\mu^2}},\quad
C_z:=\frac{64\,c_2}{\mu^2 c_\gamma},\quad
R_Y:=\frac{8(4c_1+9c_1 C_z c_\gamma)}{3\mu^2},\quad
c_\beta:=\sqrt{16\,\overline D_{yx}\,R_Y},\quad
C_y:=\frac{R_Y}{c_\beta},\\
\nu_{xz}:=\min\Big\{\frac{1}{64\hat c_1},\,\frac{C_y}{32c_\beta\hat c_1},\,\frac{3C_z}{32c_\gamma\hat c_2}\Big\},\quad
\nu_x:=\frac{\nu_{xz}}{1+\frac92 C_z c_\gamma},\quad
\nu_z:=\frac{\frac92 C_z c_\gamma\nu_{xz}}{1+\frac92 C_z c_\gamma},\\
\nu_y:=\min\Big\{\frac{1}{64L_1^2},\,\frac{C_y}{32c_\beta L_1^2}\Big\},\quad
\vartheta:=\max\Big\{\frac{1}{\nu_x},\,\frac{C_y c_\beta}{2\nu_y},\,\frac{9C_z c_\gamma}{2\nu_z}\Big\},\\
a:=\min\Big\{\frac{1}{2L_H},\,\frac{1}{2L_1 c_\beta},\,\frac{1}{2L_1 c_\gamma}\Big\},\quad
c_\rho:=\frac{\vartheta+0.53/a^2}{0.62},\quad
w:=\max\big\{1,(c_\rho a^2)^{3/2}\big\}.
\end{gather*}
Note $\rho_{k+1}\le c_\rho a^2 w^{-2/3}\le 1$, $\beta_k\le\frac{1}{2L_1}$, and $\gamma_k\le\frac{1}{2L_1}$.
Because $\beta_k\le\frac{1}{2L_1}$ implies $2L_1^2\beta_k\le\frac{1}{2\beta_k}$ and
$\frac{L_1 L_{y^*}}{2}\le\frac{L_{y^*}}{4\beta_k}$, we have $D_{yx}(\beta_k)\le\overline D_{yx}/\beta_k$,
and similarly $D_{zx}(\gamma_k)\le\overline D_{zx}/\gamma_k$. Define $\alpha_{-1}:=a w^{-1/3}$ and
\[
\mathcal U_k:=\E H(x_k)+C_y\E\Phi_y(x_k,y_k)+C_z\E\Phi_z(x_k,z_k)
+\frac{\nu_x s^x_k+\nu_y s^y_k+\nu_z s^z_k}{\alpha_{k-1}}.
\]
Combining \eqref{eq:descent}, $C_y$ times \eqref{eq:phiy}, $C_z$ times \eqref{eq:phiz}, and the
STORM term using $(1-\rho_{k+1})/\alpha_k-1/\alpha_{k-1}\le-(0.62 c_\rho-0.53/a^2)\alpha_k=-\vartheta\alpha_k$
for $w\ge 1$ (since $2^{-2/3}>0.62$) \citep{fdehbo,spaba} yields: (i) exact cancellation of $Y_k$ and $Z_k$; (ii)
nonpositivity of every $\frac{1}{\alpha_k}\E\Delta_E^2$ term because
$\frac{C_y\overline D_{yx}}{c_\beta}=\frac{1}{16}$, $\frac{C_z\overline D_{zx}}{c_\gamma}=\frac{1}{16}$,
$2(\nu_x+\nu_z)\hat c_1\le\frac{1}{32}$, and $2\nu_y L_1^2\le\frac{1}{32}$; and (iii) cancellation
of $s^x_k,s^y_k,s^z_k$ by choice of $\vartheta$. Hence
\[
\mathcal U_{k+1}-\mathcal U_k\le-\frac{\alpha_k}{2}\E\norm{\nabla H(x_k)}^2
+\frac{C_\bias}{2}\alpha_k\bias^2+2c_\rho^2\bar\sigma_\nu^2\alpha_k^3,
\]
where $\bar\sigma_\nu^2:=(\nu_x+\nu_z)\sigma_x^2+\nu_y\sigma_1^2$ and $C_\bias:=8+9C_z c_\gamma$.
Summing over $0\le k<K$ and applying $\sum_{k<K}\alpha_k\ge\frac32 a((w+K)^{2/3}-w^{2/3})$ and
$\sum_{k<K}\alpha_k^3\le a^3(1+\ln(1+K/w))$ yields the display in \Cref{thm:storm}. Under the
$\kappa$-normalization: $\overline D_{zx}\asymp\kappa^6$, $\overline D_{yx}\asymp\kappa^2$,
$c_\gamma,c_\beta\asymp\kappa^4$, $C_z\asymp\kappa^{-2}$, $C_y\asymp\kappa^2$,
$\nu_{xz}\asymp\kappa^{-6}$, $\nu_y\asymp\kappa^{-2}$, $\vartheta\asymp\kappa^8$,
$a\asymp\kappa^{-4}$, $c_\rho\asymp\kappa^8$, $w=O(1)$, $c_\rho^2 a^2\bar\sigma_\nu^2\asymp\kappa^6$,
and $\mathcal U_0=O(\kappa^2)$ for both warm $y_0$ and cold $y_0$ with $\Phi_y(x_0,y_0)=O(1)$
(since $C_y\Phi_y(x_0,y_0)=O(\kappa^2)$ matches $\nu_y s^y_0/\alpha_{-1}\asymp\kappa^2$), so
$\mathcal U_0/a\asymp\kappa^6$ and $K=\tilde O(\kappa^9\epsilon^{-1.5})$ in both regimes.

In contrast, \citet{fdehbo} define error against the exact direction $D^E_k$, introducing
(i) a $4Lr_v^2\delta$ bias inside the momentum factor bounded by $\rho_t\asymp T^{-2/3}\implies\delta\lesssim\epsilon$
in their Theorem~1 and eq.~(67), and (ii) a linear-in-$\delta$ residual $4Lr_v^2\delta+O(\delta^2)$
per step whose telescoping sum forces $\delta\lesssim T^{1/3}/T^{4/3}=T^{-1}\asymp\epsilon^{1.5}$ in
eqs.~(89)--(90). Surrogate tracking eliminates both linear terms completely. \qed

\section{Tightness and Minimax Optimality Proofs}\label{app:tight}

\subsection{Proof of \texorpdfstring{\Cref{prop:tight}(a): $p=1$}{Prop. 3(a): p=1} Forward-Difference Tightness}
Set $c:=C_f$ and $\lambda_0:=9c L_2/\mu$, and define the scalar instance ($d_x=d_y=1$, $m=n=1$)
\[
g(x,y)=\frac{3\mu}{4}(y-x)^2+\psi(y),\qquad
\psi''(y)=\frac{\mu}{2}\tanh\Big(\frac{2L_2}{\mu}y\Big),\quad \psi(0)=\psi'(0)=0,\qquad
f(x,y)=\frac{\lambda_0}{2}x^2+cy.
\]
Here $\mu\le g_{yy}\le 2\mu$ and $|\psi'''(y)|\le L_2$. Since $g_{xy}=-\frac{3\mu}{2}$ is
constant, $[\Psi^\delta]_x=-\frac{3\mu}{2}z$ is exact. At any equilibrium $(\bar x,\bar y,\bar z)$ with
$D^y=\Dt^z=\Dt^x=0$: $\bar y=y^*(\bar x)$; $\Dt^z=0$ reads
$\phi_{\bar x}(\bar z):=\frac{3\mu}{2}\bar z+[\psi'(\bar y+\delta\bar z)-\psi'(\bar y)]/\delta=c$,
giving $\frac{c}{2\mu}<\bar z<\frac{c}{\mu}\le R$; and $\Dt^x=0$ gives
$|\bar x|=\frac{3\mu\bar z}{2\lambda_0}\le\frac{3c}{2\lambda_0}=\frac{\mu}{6L_2}$, whence $|\bar y|\le\frac32|\bar x|\le\frac{\mu}{4L_2}$.
For $\delta\le\frac{\mu^2}{4L_2 c}$ and $\xi\in[\bar y,\bar y+\delta\bar z]$,
$|\xi|\le\frac{\mu}{4L_2}+\frac{\mu}{4L_2}=\frac{\mu}{2L_2}$, so $\psi'''(\xi)\ge L_2\,\mathrm{sech}^2(1)\ge 0.41 L_2$.
Since $\nabla H(\bar x)=\frac{3\mu}{2}(z^*(\bar x)-\bar z)$ and Taylor's theorem gives
$z^*(\bar x)-\bar z=\frac{\psi'''(\xi)\delta\bar z^2}{2(\frac{3\mu}{2}+\psi''(\bar y))}$, we obtain
\[
\norm{\nabla H(\bar x)}\ge\frac{3\mu}{2}\cdot\frac{0.41 L_2\delta(c/(2\mu))^2}{4\mu}\ge\frac{L_2\delta c^2}{30\mu^2},
\]
forcing $\delta=O(\sqrt\epsilon)$ to reach $\norm{\nabla H(\bar x)}^2\le\epsilon$. \qed

\subsection{Proof of \texorpdfstring{\Cref{prop:tight}(b): $p=2$}{Prop. 3(b): p=2} Central-Difference Tightness}
Let $\tilde L_3:=\min\{L_3,4L_2^2/\mu\}$, $\omega:=\sqrt{4\tilde L_3/\mu}$, $c:=C_f$, and
$\lambda_0:=9c\omega/\pi$. Define
\[
g(x,y)=\frac{\mu}{2}(y-x)^2+\psi(y),\qquad
\psi''(y)=\frac{\mu}{4}\big(1-\cos(\omega y)\big),\quad \psi(0)=\psi'(0)=0,\qquad
f(x,y)=\frac{\lambda_0}{2}x^2+cy.
\]
Here $\mu\le g_{yy}\le\frac{3\mu}{2}$, $|\psi'''(y)|\le\frac{\mu\omega}{4}\le\frac12\sqrt{\mu\tilde L_3}\le L_2$,
and $|\psi^{(4)}(y)|\le\tilde L_3\le L_3$. At any equilibrium $(\bar x,\bar y,\bar z)$ of central
differences, $\bar y=y^*(\bar x)$, $\bar z\in[\frac{2c}{3\mu},\frac{c}{\mu}]$, and
$|\bar y|\le\frac32|\bar x|\le\frac{3c}{2\lambda_0}=\frac{\pi}{6\omega}$. Whenever
$\delta\le\frac{\pi\mu}{6c\omega}$, every $\xi=\bar y+t\delta\bar z$ ($|t|\le 1$) obeys
$|\xi|\le\frac{\pi}{3\omega}$, so $\cos(\omega\xi)\ge\frac12$ and $\psi^{(4)}(\xi)\ge\frac{\tilde L_3}{2}$.
Taylor's integral remainder gives
\[
\frac{\psi'(\bar y+\delta\bar z)-\psi'(\bar y-\delta\bar z)}{2\delta}-\psi''(\bar y)\bar z
=\frac{\delta^2\bar z^3}{4}\int_{-1}^1(1-|t|)^2\psi^{(4)}(\bar y+t\delta\bar z)\,dt
\ge\frac{\tilde L_3\delta^2\bar z^3}{12},
\]
yielding $\norm{\nabla H(\bar x)}=\mu(z^*(\bar x)-\bar z)\ge\frac{\tilde L_3\delta^2(2c/(3\mu))^3/12}{3/2}
=\frac{4\tilde L_3\delta^2 c^3}{243\mu^3}$, forcing $\delta=O(\epsilon^{1/4})$. \qed

\subsection{Minimax Lower Bounds via Single-Level Embedding}\label{app:lb}
\begin{proposition}[Minimax optimality in $N$ and $\epsilon$]\label{prop:lb}
Fix $\epsilon>0$ sufficiently small:
\textup{(i)} under \Cref{as:f,as:g,as:ms} (mean-squared smoothness), any span-respecting bilevel algorithm
requires $\Omega(n+\sqrt n\epsilon^{-1})$ component-gradient calls to reach $\E\norm{\nabla H(\hat x)}^2\le\epsilon$;
\textup{(ii)} under individual smoothness, any randomized bilevel algorithm requires $\Omega(n+\sqrt n\epsilon^{-1})$ calls;
\textup{(iii)} under \Cref{as:f,as:g,as:exp}, any randomized algorithm requires $\Omega(\epsilon^{-1.5})$ calls.
\end{proposition}

\begin{proof}
Given any $L$-smooth single-level family $\{h_i\}_{i=1}^n$ with $h=\frac1n\sum_i h_i$, consider the
separable bilevel instance $F_i(x,y)=h_i(x)$, $G_j(x,y)=\frac12\norm y^2$, which satisfies
\Cref{as:f,as:g,as:ms,as:exp} with $\mu=L_1=1$, $L_2=C_f=0$, $L_f=L$, $y^*(x)\equiv 0$, and $H(x)=h(x)$.
Every query to $G_j$ is $x$-independent and known a priori, so any bilevel algorithm making $T$
queries to $\{\nabla F_i\}$ simulates a single-level incremental first-order algorithm for $h$ making
$T$ queries. Invoking the finite-sum lower bounds of \citet[Theorem~4.5]{zhougu} and \citet[Theorem~3.1]{peng}
with $\epsilon_0=\sqrt\epsilon$, and the streaming lower bound of \citet{arjevani}, establishes (i)--(iii).
\end{proof}

\begin{remark}[Complementary $\kappa$-dependent lower bounds]
\Cref{prop:lb} fixes $\kappa=1$ via single-level embedding to establish minimax optimality in
$(N,\epsilon)$. In contrast, \citet{ji26lb} recently established $\kappa$-dependent zero-respecting
first-order lower bounds of $\Omega(\kappa^{3/2}\epsilon^{-1})$ in the deterministic regime and
$\Omega(\kappa^{5/2}\epsilon^{-2})$ in the stochastic regime without mean-squared smoothness, under
the squared-norm metric $\E\norm{\nabla H}^2\le\epsilon$, leaving the exact joint $(N,\kappa,\epsilon)$
gap open.
\end{remark}

\section{Proof of Deterministic Roundoff Window \texorpdfstring{(\Cref{cor:inexact})}{}}\label{app:inexact}

Let $\widehat D$ denote surrogate directions evaluated with the bounded inexact gradients
$\norm{\widehat{\nabla F_i}-\nabla F_i}\le\eta$ and $\norm{\widehat{\nabla G_j}-\nabla G_j}\le\eta$,
and set $\widehat s^E_k:=\E\norm{v^E_k-\widehat D^E_k}^2$. For $0<\delta\le 1$, each component
forward difference incurs at most $2\eta/\delta$ error, so
$\norm{\widehat D^x-\Dt^x}\le\eta+\frac{2\eta}{\delta}\le\frac{3\eta}{\delta}=:\bar e$,
$\norm{\widehat D^z-\Dt^z}\le\bar e$, and $\norm{\widehat D^y-D^y}\le\eta\le\bar e$.
Modifying the five steps of \Cref{app:lyap,app:transfer} for FD-SPABA:
\begin{enumerate}[label=(\roman*),leftmargin=1.8em,itemsep=2pt]
\item In \eqref{eq:descent} and \eqref{eq:phiz}, decomposing via $\widehat D^E_k$ replaces $s^E_k$ by
$\widehat s^E_k$ and $\bias_\delta$ by $\bias_\delta+\bar e$ without altering the coefficients of $Y_k$ or $Z_k$.
\item In \eqref{eq:phiy}, $\E\norm{v^y_k-D^y_k}^2\le 2\widehat s^y_k+2\eta^2$ doubles $w_y$ from
$\frac{C_y\beta}{2}$ to $C_y\beta$ and adds $C_y\beta\eta^2$ to the Lyapunov residual.
\item Since roundoff errors are deterministic functions of index and query point, the PAGE minibatch
difference satisfies $\E[\widehat D^E_{k+1;I}-\widehat D^E_{k;I}\mid\cF_{k+1}]=\widehat D^E_{k+1}-\widehat D^E_k$,
and $\norm{\widehat D^E_{k+1;I}-\widehat D^E_{k;I}}^2\le 2\norm{\Dt^E_{k+1;I}-\Dt^E_{k;I}}^2+8\bar e^2$
for $E\in\{x,z\}$ (with $8\eta^2$ for $E=y$), yielding
$\widehat s^E_{k+1}\le(1-p)\widehat s^E_k+\frac{1-p}{b}(2Q^E_k+8\bar e^2)$ for $E\in\{x,z\}$
(and $8\eta^2$ for $E=y$).
\item Setting $A_E=w_E/p$ scales $(\Omega_1,\Omega_2,\Omega_B)$ to $(2\Omega_1,2\Omega_2,4\Omega_B)$,
preserving all nonpositivity conditions of \Cref{thm:transfer} with the same $\kappa$-orders.
\item Because $\frac{1-p}{pb}\le 1$ ($b\ge\sqrt N$), the estimator recursion adds
$8(w_x+w_z)\bar e^2+8w_y\eta^2$. Summing with
$(4\alpha+\frac92 C_z\gamma)(\bias_\delta+\bar e)^2+C_y\beta\eta^2\le
(8\alpha+9C_z\gamma)(\bias_\delta^2+\bar e^2)+C_y\beta\eta^2$, using $w_y=C_y\beta$,
multiplying by $2/\alpha$, and bounding $9\eta^2\le\bar e^2$ (for $\delta\le 1$) produces
\[
\min_{0\le k<K}\E\norm{\nabla H(x_k)}^2
\le\frac{2(\cL_0-H^*)}{K\alpha}+2C_\bias\bias_\delta^2+\Gamma_{\mathrm{in}}\bar e^2
=\frac{2(\cL_0-H^*)}{K\alpha}+\frac12 C_\bias L_2^2 R^4\delta^2+9\Gamma_{\mathrm{in}}\frac{\eta^2}{\delta^2},
\]
with $\Gamma_{\mathrm{in}}:=2C_\bias+\frac{16(w_x+w_z)}{\alpha}+\frac{2C_y\beta}{\alpha}
=32+\frac{90C_z\gamma}{\alpha}+\frac{2C_y\beta}{\alpha}=\Theta(\kappa^6)$.
\end{enumerate}
Minimizing $\frac12 C_\bias L_2^2 R^4\delta^2+9\Gamma_{\mathrm{in}}\eta^2\delta^{-2}$ over the
admissible interval $(0,\delta_{\max}]$ with $\delta_{\max}:=\min\{1,L_1/(L_2R)\}$ yields
$\delta_*=\min\{\delta_{\max},\delta_{\mathrm{unc}}\}$, where
$\delta_{\mathrm{unc}}:=(18\Gamma_{\mathrm{in}}/C_\bias)^{1/4}\sqrt{\eta/(L_2 R^2)}=\Theta(\sqrt\eta)$.
Whenever $\delta_{\mathrm{unc}}\le\delta_{\max}$, $\delta_*=\delta_{\mathrm{unc}}$ attains the
minimum residual $\epsilon_\eta=3\sqrt{2C_\bias\Gamma_{\mathrm{in}}}\,L_2 R^2\eta=O(\kappa^6\eta)$.
Note that $(\Gamma_{\mathrm{in}}/C_\bias)^{1/4}\asymp\kappa$ cancels $1/R\asymp\kappa^{-1}$, leaving
$\delta_{\mathrm{unc}}=\Theta(\sqrt\eta)$ independent of $\kappa$ in order (cf.\ classical finite-difference balance
in \citealp{more12,berahas22}). \qed

\section{Experimental Protocol, Clipping Control, and Full Benchmark Tables}\label{app:exp-details}

\begin{figure}[ht]
\centering
\includegraphics[width=0.92\linewidth]{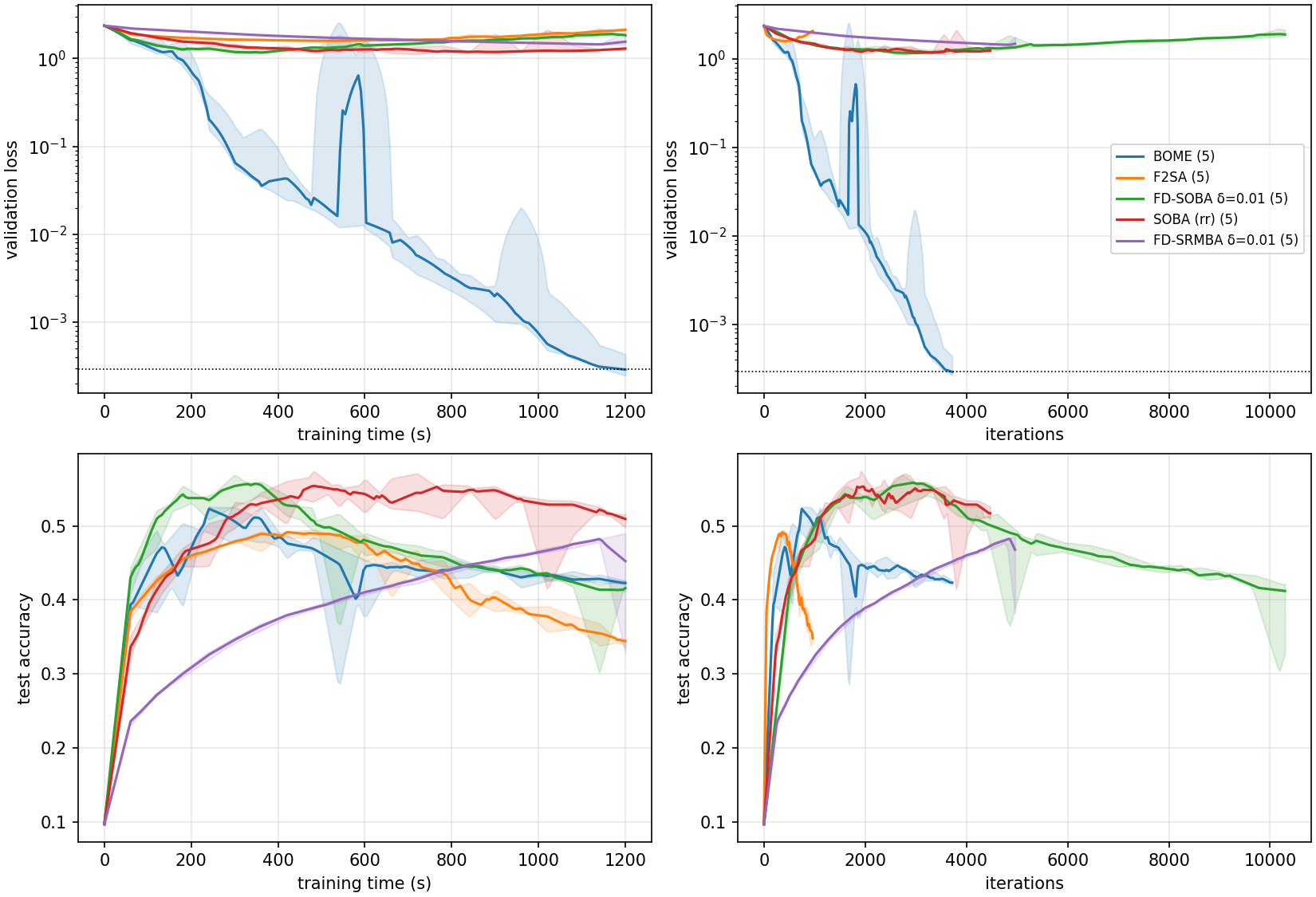}
\caption{CIFAR-10 data hyper-cleaning trajectories over 20 minutes on RTX 4090D (5 seeds; median
with min--max band). FD-SOBA aligns iteration-for-iteration with SOBA-rr at $2.27\times$ higher
throughput, FD-SRMBA decreases monotonically at lower speed, F2SA stalls early, and BOME
overfits validation labels toward zero validation loss without improving test accuracy.}
\label{fig:cleaning}
\end{figure}

\paragraph{Benchmark setups.}
In \Cref{sec:exp-sc}, \texttt{IJCNN1} ($N=141\,691$, $d=22$), \texttt{a9a} ($N=48\,842$, $d=123$),
and \texttt{Covtype} ($N=464\,809$ after $0.8^2$ train/val split, $d=54$, $7$ classes) follow
the \texttt{benchopt} $\ell_2$-logistic bilevel protocol \citep{benchopt,dagreou22} with batch size
$b=64$, $R=10$, and \texttt{float32} arithmetic over 10 seeds ($7.9\times 10^6$ iterations or
600\,s). Existing literature baselines in \Cref{sec:setup} include two-timescale and single-loop
variants such as FSLA \citep{li22fsla} and MA-SOBA \citep{chen24masoba}. In \Cref{sec:exp-dnn}, ResNet-18-GN ($11.2\times 10^6$ parameters,
width 1, SiLU activations, GroupNorm, $\mu=5\times 10^{-4}$) is evaluated on CIFAR-10 with 40\%
symmetric label corruption on an RTX 4090D GPU ($B=256$, $R=10^3$, $\gamma\approx 6\times 10^{-3}$,
$(s_y,s_x)=(0.01,300)$, 5 seeds, 20 min) against \texttt{torch.func} exact HVPs \citep{pearlmutter}
and DARTS-style single-step approximations \citep{liu19darts}. Under the same 5-seed protocol,
FD-SRMBA ($\eta=0.5$, $w=1$), F2SA ($K=5$ inner steps), and BOME ($K=5$ inner steps, $\eta=0.5$)
select $(s_y,s_x)=(0.01,1000)$, $(0.03,1000)$, and $(0.03,1000)$ from 5-minute tuning grids;
because BOME updates its single lower-level $y$ with $\nabla_y f + \lambda\nabla_y g$, its
coupled $y$ memorizes clean validation labels (\texttt{val\_acc}\,$=1.00$, \texttt{test\_loss}\,$=2.76$)
rather than learning clean sample weights, and even at its peak test-accuracy checkpoint ($0.523$
at $240$\,s, AUC $0.532$) trails FD-SOBA ($0.555$, AUC $0.851$). Training trajectories across all
five 20-minute CIFAR-10 solvers appear in \Cref{fig:cleaning}.

\begin{figure}[ht]
\centering
\includegraphics[width=0.58\linewidth]{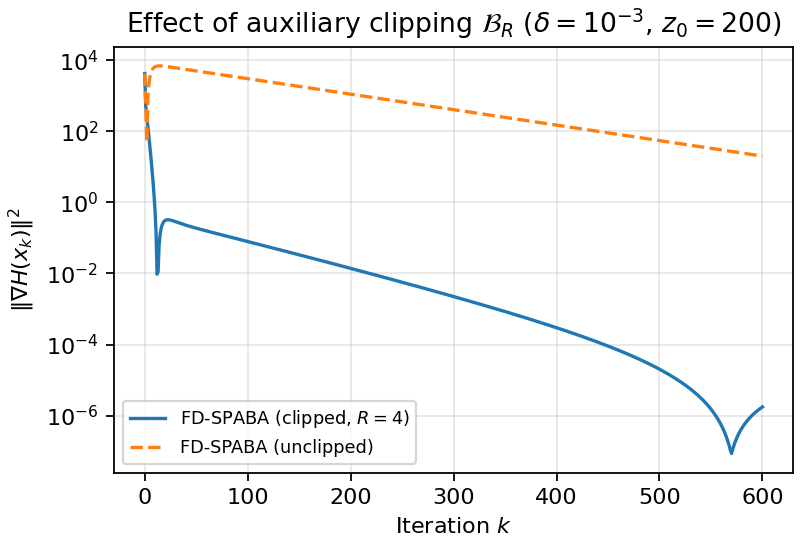}
\caption{Synthetic clipping ablation at $\delta=10^{-3}$ ($z_0=200$, $R=4$, 5 seeds): clipping onto
$\cB_R$ achieves $10^{-6}$ stationarity, whereas unclipped updates stall above $10^1$.}
\label{fig:clipping}
\end{figure}

\paragraph{Verified synthetic clipping control (\Cref{prop:clip}).}
To test \Cref{prop:clip} empirically, we run FD-SPABA for 600 steps across 5 seeds on the
multi-sample strongly convex $\tanh$ bilevel construction with $d_y=32$, $\mu=0.5$, $L_2=2.0$,
$C_f=1.0$, and large initial auxiliary vector $z_0=200$, comparing clipped ($\cB_R$, $R=4$) against
unclipped updates (\Cref{tab:clip,fig:clipping}). Clipping prevents the $\Omega(\mu/\delta)$ blow-up completely
across all four decades.

\begin{table}[ht]
\centering
\caption{Five-seed clipping ablation ($z_0=200$, $R=4$) validating \Cref{prop:clip}: mean final
$\norm{\nabla H(x)}^2$ and diverged seeds out of 5.}
\label{tab:clip}
\small
\begin{tabular}{@{}lcccc@{}}
\toprule
$\delta$ & Clipped ($R=4$) & Unclipped & Unclipped / Clipped & Diverged\\
\midrule
$10^{-1}$ & $5.70\times 10^{-2}$ & $4.62\times 10^{-2}$ & $0.81\times$ & 0 / 0\\
$10^{-2}$ & $1.77\times 10^{-3}$ & $9.92$ & $5.61\times 10^{3}\times$ & 0 / 0\\
$10^{-3}$ & $1.76\times 10^{-6}$ & $19.79$ & $1.13\times 10^{7}\times$ & 0 / 0\\
$10^{-4}$ & $1.31\times 10^{-5}$ & $20.64$ & $1.58\times 10^{6}\times$ & 0 / 0\\
\bottomrule
\end{tabular}
\end{table}

\paragraph{Verified Section 5.1 statistical equivalence tables and baseline diagnostics.}
On \texttt{IJCNN1} ($\delta=10^{-2}$, 10 seeds), seed-paired TOST equivalence within margin $M=1.25$
holds for both FD-SAGA vs.\ exact SAGA (geometric-mean ratio $1.107$ $[1.016, 1.204]$,
$p_{\mathrm{TOST}}=0.0254$) and FD-SFFBA vs.\ exact SFFBA ($0.976$ $[0.853, 1.132]$,
$p_{\mathrm{TOST}}=0.0205$), while FD-SPABA vs.\ exact SPABA yields ratio $1.178$ $[1.001, 1.363]$
($p=0.158$). On \texttt{a9a} ($\delta=10^{-2}$, 10 seeds), TOST equivalence holds strictly for
both FD-SAGA vs.\ exact SAGA ($1.001$ $[0.957, 1.045]$, $p_{\mathrm{TOST}}<10^{-4}$) and FD-SFFBA
vs.\ exact SFFBA ($0.981$ $[0.909, 1.054]$, $p_{\mathrm{TOST}}=0.0009$), while FD-SPABA vs.\ exact
SPABA attains ratio $0.867$ $[0.60, 1.14]$. \Cref{tab:delta_paired} details the full
forward-vs.-central $\delta$-sweep on both \texttt{IJCNN1} and \texttt{a9a} (note $10^{-5}$
diverges on $10/10$ seeds in \texttt{float32}). In 3-seed Stage-A grids, F2SA achieves low $H$
on subsets of seeds ($\Delta\lambda=0.1$) at the cost of outer-variable blow-up ($\norm{x}^2>10^6$,
disqualified by automated selection); the winning finite configs stall in flat suboptimal basins
($H=.281$ on \texttt{IJCNN1}; $H=.348$ with $2/10$ $\norm{x}^2>10^{21}$ on \texttt{a9a}). On \texttt{Covtype} ($\delta=10^{-2}$, 10 seeds, \texttt{eval\_freq}\,$=32\,768$), TOST equivalence
holds strictly across all three variance-reduced pairs at $M=1.25$ ($p_{\mathrm{TOST}}<10^{-4}$):
FD-SPABA vs.\ SPABA ($1.002$ $[1.002, 1.003]$), FD-SFFBA vs.\ SFFBA ($1.001$ $[1.001, 1.001]$), and
FD-SAGA vs.\ SAGA ($1.004$ $[1.004, 1.005]$). Stochastic single-loop solvers reach $2\text{--}3$
checkpoints ($65\,536\text{--}98\,304$ steps, compute $10.0\text{--}23.5$\,s) before the $600$\,s
wall-clock cap dominated by full-dataset L-BFGS evaluation, whereas F2SA performs $10$ inner
updates per outer step ($71.3$\,s compute, $6.04\times 10^{-11}$, $H=.6525$) and full-batch BOME
reaches $4.79\times 10^{-3}$ ($H=.9603$, $318.7$\,s). In 3-seed Stage-A grids (\texttt{eval\_freq}\,$=32\,768$),
SAGA, SFFBA, and SPABA reach $1.51$--$2.02\times 10^{-3}$ at $(0.0156,1)$ and $(0.0078,1)$.

\begin{table}[ht]
\centering
\caption{Seed-paired FD-SPABA / SPABA geometric-mean ratios across $\delta$ on \texttt{IJCNN1} and
\texttt{a9a} (10 seeds, with $p_{\mathrm{TOST}}$ at $M=1.25$; ``---'' denotes 0/10 surviving runs).}
\label{tab:delta_paired}
\small
\begin{tabular}{@{}lcccc@{}}
\toprule
$\delta$ & \texttt{IJCNN1} $p=1$ ($p_{\mathrm{TOST}}$) & \texttt{IJCNN1} $p=2$ ($p_{\mathrm{TOST}}$) & \texttt{a9a} $p=1$ ($p_{\mathrm{TOST}}$) & \texttt{a9a} $p=2$ ($p_{\mathrm{TOST}}$)\\
\midrule
$10^{-5}$ & --- & --- & --- & ---\\
$10^{-4}$ & 27.96 (1.000) & 10.14 (1.000) & 2.490 (1.000) & 2.355 (1.000)\\
$10^{-3}$ & 1.431 (0.895) & 0.984 (0.069) & 0.960 (0.036) & 1.096 (0.002)\\
$3\times 10^{-3}$ & 1.084 (0.097) & 1.037 (0.072) & 1.024 (0.010) & 0.981 ($<10^{-3}$)\\
$10^{-2}$ & 1.178 (0.287) & 1.139 (0.129) & 0.970 (0.003) & 0.980 (0.001)\\
$3\times 10^{-2}$ & 1.276 (0.597) & 0.993 ($<10^{-3}$) & 0.974 (0.009) & 0.983 (0.001)\\
$10^{-1}$ & 1.406 (0.798) & 0.990 (0.001) & 0.853 (0.238) & 0.930 (0.013)\\
$3\times 10^{-1}$ & 3.010 (1.000) & 0.788 (0.560) & 0.800 (0.498) & 0.998 ($<10^{-3}$)\\
$1.0$ & --- & 1.093 (0.262) & --- & 0.962 (0.002)\\
\bottomrule
\end{tabular}
\end{table}

\paragraph{Section 5.2 high-dimensional strongly convex benchmark.}
The convolutional $\log\cosh$ task in \Cref{sec:exp-hd} couples $y\in\R^{16\times 80\times 80}$
($d_y=102\,400$) with $x\in\R^{64}$ over $m=n=64$ ($N=128$, $k_{\mathrm{sub}}=8$, $\mu=0.05$,
$\tau=0.25$) on an NVIDIA L4 GPU (\texttt{PyTorch 2.14.1}, TF32 disabled, $R=100$,
$\gamma=0.439$, $\delta=10^{-2}$). Step sizes $(\eta_y,\eta_x)$ tuned on seed~1 under a $45$\,s
budget select $(0.1,0.2)$ for SPABA and SFFBA and $(0.05,0.2)$ for SAGA; all six variants then
run for $150$\,s across 5 seeds (\Cref{tab:conv_hd}).

\begin{table}[ht]
\centering
\caption{Section 5.2 high-dimensional strongly convex results ($d_y=102\,400$, 5 seeds on NVIDIA L4,
$150$\,s training budget; geometric mean $\norm{\nabla H}^2$, median $H$, passes, throughput, and
allocated GPU memory above the $0.24$\,GB model/data baseline).}
\label{tab:conv_hd}
\scriptsize
\setlength{\tabcolsep}{3.5pt}
\begin{tabular}{@{}lcccccc@{}}
\toprule
Method & Final $\norm{\nabla H}^2$ & Final $H$ & Passes & it/s & Train Mem & Peak Mem\\
\midrule
SPABA (rr) & $3.755\times 10^{-3}$ & $181.322$ & $198.4$ & $3.05$ & $3.885$\,G & $4.132$\,G\\
FD-SPABA (Ours) & $1.140\times 10^{-3}$ & $181.205$ & $467.8$ & $4.84$ & $1.375$\,G & $4.132$\,G\\
SFFBA (rr) & $2.688\times 10^{-3}$ & $181.276$ & $198.6$ & $3.51$ & $3.905$\,G & $4.206$\,G\\
FD-SFFBA (Ours) & $7.961\times 10^{-4}$ & $181.185$ & $465.6$ & $5.50$ & $1.439$\,G & $4.206$\,G\\
SAGA (rr) & $2.479\times 10^{-3}$ & $181.268$ & $197.6$ & $3.22$ & $6.321$\,G & $6.562$\,G\\
FD-SAGA (Ours) & $8.460\times 10^{-4}$ & $181.187$ & $448.8$ & $4.89$ & $2.313$\,G & $4.205$\,G\\
\bottomrule
\end{tabular}
\end{table}

\paragraph{Completed experimental summary and hyperparameter selections.}
\Cref{tab:pending} summarizes the completed 10-seed strongly convex \Cref{sec:exp-sc} runs,
5-seed high-dimensional \Cref{sec:exp-hd} runs, and 5-seed CIFAR-10 \Cref{sec:exp-dnn} baselines.

\begin{table}[ht]
\centering
\caption{Summary of completed Section 5.1--5.3 benchmark runs, tuned step sizes, final metrics, and wall times.}
\label{tab:pending}
\scriptsize
\setlength{\tabcolsep}{2.2pt}
\begin{tabular}{@{}lcccc@{}}
\toprule
Experiment & Solvers & Best $(s_y, r)$ & Final Metric & Wall Time\\
\midrule
\texttt{IJCNN1} baselines (10s) & FdeHBO / BOME / F2SA & $(2,1)$/$(1,.1)$/$(.25,1)$ & $4.5{\times}10^{-8}$ / $3.5{\times}10^{-6}$ / $1.4{\times}10^{-8}$ ($H{=}.28$) & 308/543/445\,s\\
\texttt{a9a} VR paired (10s) & FD-SPABA/SFFBA/SAGA & $(1,1)$/$(.25,.3)$/$(.25,.3)$ & $1.0{\times}10^{-9}$ / $2.1{\times}10^{-9}$ / $1.2{\times}10^{-9}$ & 218/160/63\,s\\
\texttt{a9a} baselines (10s) & FdeHBO / BOME / F2SA & $(2,.3)$/$(1,.3)$/$(.125,1)$ & $9.7{\times}10^{-9}$ / $2.2{\times}10^{-6}$ / $1.8{\times}10^{-8}$ ($H{=}.35$) & 210/417/329\,s\\
\texttt{Covtype} Stage-B (10s) & VR (FD) / F2SA & $(.008,1)$--$(.016,.1)$ & $2.3$--$3.6{\times}10^{-4}$ / $6.0{\times}10^{-11}$ & 14--24 / 71\,s\\
Sec.\ 5.2 $d_y{=}102\,400$ (5s) & FD-SPABA / SFFBA / SAGA & $(.1,.2)$ / $(.05,.2)$ & $0.8$--$1.1{\times}10^{-3}$ ($1.52$--$1.59{\times}$) & 150\,s (L4)\\
Sec.\ 5.3 CIFAR-10 (5s) & FD-SRMBA / F2SA / BOME & $(.01,10^3)$/$(.03,10^3)$ & Val.\ $1.44$ / $1.59$ / $0.00^\dagger$ (Acc.\ $.484$/.$488$/.$424$) & 1200\,s (4090D)\\
\bottomrule
\end{tabular}
\end{table}

\begin{thebibliography}{99}

\bibitem[Arjevani et~al.(2023)]{arjevani}
Y.~Arjevani, Y.~Carmon, J.~C. Duchi, D.~J. Foster, N.~Srebro, and B.~Woodworth.
Lower bounds for non-convex stochastic optimization.
\emph{Mathematical Programming}, 199:165--214, 2023.

\bibitem[Arbel and Mairal(2022)]{arbel22amigo}
M.~Arbel and J.~Mairal.
Amortized implicit differentiation for stochastic bilevel optimization.
In \emph{ICLR}, 2022.

\bibitem[Berahas et~al.(2022)]{berahas22}
A.~S. Berahas, L.~Cao, K.~Choromanski, and K.~Scheinberg.
A theoretical and empirical comparison of gradient approximations in derivative-free optimization.
\emph{Foundations of Computational Mathematics}, 2022.

\bibitem[Chen et~al.(2024)]{chen24masoba}
X.~Chen, T.~Xiao, and K.~Balasubramanian.
Optimal algorithms for stochastic bilevel optimization under relaxed smoothness conditions.
\emph{Journal of Machine Learning Research}, 25, 2024.

\bibitem[Chen et~al.(2025a)]{chen25f2ba}
L.~Chen, Y.~Ma, and J.~Zhang.
Near-optimal nonconvex-strongly-convex bilevel optimization with fully first-order oracles.
\emph{Journal of Machine Learning Research}, 26(109), 2025.

\bibitem[Chen et~al.(2025b)]{chen25f2sap}
L.~Chen, J.~Li, E.~M. Chayti, and J.~Zhang.
Faster gradient methods for highly-smooth stochastic bilevel optimization.
arXiv:2509.02937, 2025.

\bibitem[Chen et~al.(2026)]{chen26sico}
X.~Chen, M.~Yang, Q.~Hu, and T.~Yang.
A single-loop, constant-batch first-order penalty method for stochastic bilevel optimization.
arXiv:2610.07290, 2026.

\bibitem[Chu et~al.(2024)]{spaba}
T.~Chu, D.~Xu, W.~Yao, and J.~Zhang.
SPABA: A single-loop and probabilistic stochastic bilevel algorithm achieving optimal sample complexity.
In \emph{ICML}, 2024.

\bibitem[Chu et~al.(2026)]{pnpbo}
T.~Chu, D.~Xu, W.~Yao, C.~Yu, and J.~Zhang.
A provably convergent plug-and-play framework for stochastic bilevel optimization.
\emph{Journal of Machine Learning Research}, 27, 2026.

\bibitem[Dagr\'eou et~al.(2022)]{dagreou22}
M.~Dagr\'eou, P.~Ablin, S.~Vaiter, and T.~Moreau.
A framework for bilevel optimization that enables stochastic and global variance reduction algorithms.
In \emph{NeurIPS}, 2022.

\bibitem[Dagr\'eou et~al.(2024)]{dagreou24}
M.~Dagr\'eou, T.~Moreau, S.~Vaiter, and P.~Ablin.
A lower bound and a near-optimal algorithm for bilevel empirical risk minimization.
In \emph{AISTATS}, 2024.

\bibitem[Defazio and Bottou(2019)]{defazio19}
A.~Defazio and L.~Bottou.
On the ineffectiveness of variance reduced optimization for deep learning.
In \emph{NeurIPS}, 2019.

\bibitem[Ghadimi and Wang(2018)]{ghadimi18bsa}
S.~Ghadimi and M.~Wang.
Approximation methods for bilevel programming.
arXiv:1802.02246, 2018.

\bibitem[Grazzi et~al.(2020)]{grazzi20}
R.~Grazzi, L.~Franceschi, M.~Pontil, and S.~Salzo.
On the iteration complexity of hypergradient computation.
In \emph{ICML}, 2020.

\bibitem[Gu et~al.(2026)]{gu26sgha}
Z.~Gu, Q.~Wu, and J.~Yang.
SGHA: A single-loop fully first-order algorithm for nonconvex-strongly-convex bilevel optimization.
arXiv:2608.23211, 2026.

\bibitem[Hong et~al.(2023)]{hong23ttsa}
M.~Hong, H.-T. Wai, Z.~Wang, and Z.~Yang.
A two-timescale stochastic algorithm framework for bilevel optimization: Complexity analysis and application to actor-critic.
\emph{SIAM Journal on Optimization}, 2023.

\bibitem[Huang(2024)]{hjfbio}
F.~Huang.
Optimal Hessian/Jacobian-free nonconvex-PL bilevel optimization.
In \emph{ICML}, 2024.

\bibitem[Ji et~al.(2021)]{ji21stocbio}
K.~Ji, J.~Yang, and Y.~Liang.
Bilevel optimization: Convergence analysis and enhanced design.
In \emph{ICML}, 2021.

\bibitem[Ji et~al.(2022)]{ji22loops}
K.~Ji, M.~Liu, Y.~Liang, and L.~Ying.
Will bilevel optimizers benefit from loops.
In \emph{NeurIPS}, 2022.

\bibitem[Ji(2026)]{ji26lb}
K.~Ji.
Lower complexity bounds for nonconvex-strongly-convex bilevel optimization with first-order oracles.
In \emph{ICML}, 2026.

\bibitem[Khanduri et~al.(2021)]{khanduri21sustain}
P.~Khanduri, S.~Zeng, M.~Hong, H.-T. Wai, Z.~Wang, and Z.~Yang.
A near-optimal algorithm for stochastic bilevel optimization via double-momentum.
In \emph{NeurIPS}, 2021.

\bibitem[Kwon et~al.(2023)]{f2sa}
J.~Kwon, D.~Kwon, S.~Wright, and R.~Nowak.
A fully first-order method for stochastic bilevel optimization.
In \emph{ICML}, 2023.

\bibitem[Kwon et~al.(2024)]{kwon24penalty}
J.~Kwon, D.~Kwon, S.~Wright, and R.~Nowak.
On penalty methods for nonconvex bilevel optimization and first-order stochastic approximation.
In \emph{ICLR}, 2024.

\bibitem[Li et~al.(2022)]{li22fsla}
J.~Li, B.~Gu, and H.~Huang.
A fully single loop algorithm for bilevel optimization without Hessian inverse.
In \emph{AAAI}, 2022.

\bibitem[Liu et~al.(2019)]{liu19darts}
H.~Liu, K.~Simonyan, and Y.~Yang.
DARTS: Differentiable architecture search.
In \emph{ICLR}, 2019.

\bibitem[Liu et~al.(2022)]{liu22bome}
B.~Liu, M.~Ye, S.~Wright, P.~Stone, and Q.~Liu.
BOME! Bilevel optimization made easy: A simple first-order approach.
In \emph{NeurIPS}, 2022.

\bibitem[Ma et~al.(2026)]{ma26fab}
Y.~Ma, X.~Wang, W.~Yao, and J.~Zhang.
FAB: A first-order AB-based gradient algorithm for distributed bilevel optimization over time-varying directed graphs.
In \emph{ICML}, 2026.

\bibitem[Mor\'e and Wild(2012)]{more12}
J.~J. Mor\'e and S.~M. Wild.
Estimating derivatives of noisy simulations.
\emph{ACM Transactions on Mathematical Software}, 38(3), 2012.

\bibitem[Moreau et~al.(2022)]{benchopt}
T.~Moreau, M.~Massias, A.~Gramfort, P.~Ablin, et~al.
Benchopt: Reproducible, efficient and collaborative optimization benchmarks.
In \emph{NeurIPS}, 2022.

\bibitem[Pan and Yang(2026)]{mrtfd}
L.~Pan and J.~Yang.
Optimal stochastic bilevel optimization with first-order oracles.
arXiv:2610.01843, 2026.

\bibitem[Pearlmutter(1994)]{pearlmutter}
B.~A. Pearlmutter.
Fast exact multiplication by the Hessian.
\emph{Neural Computation}, 6(1):147--160, 1994.

\bibitem[Peng et~al.(2026)]{peng}
Y.~Peng, Z.~Tang, and W.~Jia.
Dense weak hiding: Closing complexity gaps in nonconvex and PL finite-sum optimization under individual smoothness.
arXiv:2609.00045, 2026.

\bibitem[Sow et~al.(2022)]{sow22pzobo}
D.~Sow, K.~Ji, and Y.~Liang.
On the convergence theory for Hessian-free bilevel algorithms.
In \emph{NeurIPS}, 2022.

\bibitem[Wu et~al.(2026)]{minimaxcost}
W.~Wu, H.~Zhang, C.~Zhang, Y.~Li, et~al.
The minimax cost of smoothness in fully first-order stochastic bilevel optimization.
arXiv:2610.03638, 2026.

\bibitem[Yang et~al.(2021)]{yang21mrbo}
J.~Yang, K.~Ji, and Y.~Liang.
Provably faster algorithms for bilevel optimization.
In \emph{NeurIPS}, 2021.

\bibitem[Yang et~al.(2023)]{fdehbo}
Y.~Yang, P.~Xiao, and K.~Ji.
Achieving $O(\epsilon^{-1.5})$ complexity in Hessian/Jacobian-free stochastic bilevel optimization.
In \emph{NeurIPS}, 2023.

\bibitem[Yang et~al.(2026)]{yang26fsba}
S.~Yang, C.~Liu, L.~Chen, and J.~C.~S. Lui.
Second-order bilevel optimization with accelerated convergence rates.
In \emph{ICML}, 2026.

\bibitem[Zhang et~al.(2026a)]{closinggap}
H.~Zhang, W.~Wu, C.~Zhang, Y.~Li, et~al.
Closing the accuracy gap in stochastic first-order bilevel optimization.
arXiv:2610.03633, 2026.

\bibitem[Zhang et~al.(2026b)]{zhang26decpl}
Y.~Zhang, X.~Zhang, M.~T. Thai, J.~Wu, and H.~Gao.
Convergence analysis of decentralized Hessian-/Jacobian-free algorithm for nonconvex stochastic bi-level optimization.
In \emph{ICML}, 2026.

\bibitem[Zhou and Gu(2019)]{zhougu}
D.~Zhou and Q.~Gu.
Lower bounds for smooth nonconvex finite-sum optimization.
In \emph{ICML}, 2019.

\bibitem[Zhou and Niu(2026)]{sicbo}
Q.~Zhou and S.~Niu.
Accelerating finite-sum bilevel optimization with fully first-order oracles.
arXiv:2610.24538, 2026.

\end{thebibliography}
\end{document}